\documentclass[11pt]{article}
\usepackage[margin=25mm]{geometry}
\usepackage{amsmath,amssymb,graphicx,booktabs}
\usepackage[hidelinks]{hyperref}
\title{AutoNN-DIC: A Unified Neural Field for Temporal Tracking and Stereo Matching in Digital Image Correlation}
\author{Xianglong Guo\\[3pt]
\small Institute of Solid Mechanics, School of Aeronautic Science and Engineering,\\
\small Beihang University, Beijing 100191, China}
\date{}
\begin{document}
\maketitle
\begin{abstract}
Digital image correlation (DIC) estimates motion from the changing appearance of a speckled surface. In stereo DIC, the same texture must also establish correspondences between cameras, where the admissible motion is restricted by calibration. We present AutoNN-DIC, a pair-specific neural field formulation that treats these tasks as vector and scalar instances of the same optimization problem. Promptable segmentation selects the specimen. Sparse image features initialize a global coordinate network, and a continuous residual field represents local variations in motion or disparity. As the image fit progresses, the feature constraint decays to zero. The residual distribution then determines whether to introduce finer spatial coefficients or to increase the number of observations on the existing grid. On simulated spherical and cylindrical surfaces, depth root-mean-square errors were 1.41 and 1.14~$\mu$m, respectively, compared with 5.05 and 5.58~$\mu$m for G-RAFT. When all three correspondence fields were fitted independently, the out-of-plane displacement error was 0.94~$\mu$m in bending and 0.85~$\mu$m in axial translation. A separate planar test combining rotation and nonuniform deformation gave a mean endpoint error of 0.00485 pixels. Experiments on four objects illuminated by projected speckles show that a low reprojection residual can coexist with weak local image agreement. Absolute displacement accuracy is assessed in simulation only.
\end{abstract}

\section{Introduction}
Digital image correlation (DIC) measures deformation by following the motion of a random surface pattern as a specimen is loaded. Because the displacement field is resolved over a region rather than at a few instrumented locations, DIC can reveal where deformation concentrates and how it develops during loading \cite{hild,panreview}. The measurement depends on a simple physical requirement: each tracked neighbourhood must remain associated with the same material throughout the test. Even when the speckles adhere perfectly to the specimen, the images may provide ambiguous evidence of their motion. A small neighbourhood can contain too little distinctive texture to locate it uniquely, whereas a larger one can span a region in which the displacement varies appreciably.

Conventional subset DIC addresses this ambiguity by fitting a local displacement function to the grey levels in a reference subset and its deformed counterpart. The choice of subset size depends on the information carried by the local intensity gradients \cite{panwindow}. Increasing the subset size can improve the conditioning of the fit, but it can also introduce bias when the assumed shape function does not resolve the displacement variation within the subset \cite{schreier}. Second-order shape functions provide additional degrees of freedom in such regions \cite{lucary}. Global DIC takes a different approach by coupling the displacements of neighbouring points through a common spatial basis \cite{besnard}. In both approaches the representation determines which displacement fields can be resolved, while the correlation criterion determines how strongly the image data support each field.

These distinctions become particularly important when the displacement is large compared with the speckle spacing. An iterative subpixel fit can reduce its residual around an incorrect group of speckles. Normalized correlation criteria reduce the influence of brightness and contrast variations \cite{criteria}, but normalization alone does not bring an incorrect initial estimate into the neighbourhood of the true match. Reliability-guided search and adaptive selection of correlation parameters address this difficulty by using the quality of the available matches to guide further calculations \cite{path,smart}. The practical challenge is to retain a sufficiently broad search where the initial estimate is unreliable without sacrificing the spatial resolution of the final displacement field.

Deep learning has provided alternative ways to infer dense displacement fields from speckle images. Convolutional methods learn a mapping from an image pair to displacement or strain \cite{bouk,duan,deepdic}. The range of deformation represented during training has motivated the use of prescribed deformation families in DIC-Net \cite{dicnet} and operator learning in DICNO \cite{dicno}. Recursive residual estimation \cite{rthree}, all-pairs correlation \cite{raft} and global motion aggregation \cite{gma} offer different ways of using information beyond the immediate vicinity of an initial match. A complementary line of work uses image consistency, task-specific optimization or mechanical constraints to estimate the displacement from the images under study \cite{unsup,task,cheng,mcnn}.

In our previous two-dimensional DIC formulation \cite{prior}, the dominant in-plane motion was estimated by rigid registration before a continuous neural field was fitted to the residual displacement. A hybrid Kolmogorov--Arnold network and multilayer perceptron (KAN--MLP) \cite{kan} represented the residual field, and a structural correlation objective reduced sensitivity to changes in grey level. This separation allows a large common motion to be removed before the network resolves smaller spatial variations. Its effectiveness nevertheless depends on which image regions determine the common motion. For example, if a patterned specimen bends in front of a stationary textured support, the strongest correlation peak may describe the support. Excluding the background from the final displacement plot cannot correct an initial transformation already biased by that background.

Automatic selection of the speckled region has consequently become part of DIC algorithm design. Feng et al.\ combined speckle segmentation and displacement estimation in SCorrNet \cite{scorr}. Leu et al.\ used image segmentation to support spatially adaptive DIC on complex geometries \cite{leumask}. Promptable segmentation \cite{samone,sam} offers a means of selecting the patterned specimen independently in images with different viewpoints or loading states. For displacement measurement, the relevant question is how much this selection changes the recovered motion. Agreement with a known silhouette alone cannot establish whether the excluded texture would have influenced registration.

A second limitation of two-dimensional DIC arises when the specimen moves out of the image plane. Under perspective projection, a change in camera distance changes the apparent separation of speckles even in the absence of in-plane strain \cite{suttonplane}. Three-dimensional DIC (3D-DIC) uses a calibrated stereo pair to recover the spatial motion of material points \cite{luostereo}. This combination of stereo correspondence and temporal tracking underlies implementations such as Ncorr-based DuoDIC \cite{ncorr,duodic}, MultiDIC \cite{multidic} and iCorrVision-3D \cite{icorr}. Learned approaches, including StrainNet-3D and the coarse-to-fine method of Liu, Qian and Pan, have also been developed for stereo speckle measurements \cite{strainnet,graft}.

Extending a pair-specific neural field to 3D-DIC raises a question that does not arise in single-camera tracking: should a change of viewpoint and a change of loading state be estimated in the same way? In a rectified stereo pair, the corresponding point lies on a known image row. Zhong et al.\ used epipolar geometry to restrict stereo search \cite{zhongepi}, and Qian et al.\ combined geometric and grey-level criteria to screen integer-pixel candidates \cite{qianepi}. Between loading states, a material point can move in either image direction. Applying the same restriction to temporal correlation would suppress genuine displacement.

A second distinction concerns the spatial distribution of the image motion. A dominant translation can bring most of a planar specimen into registration, but no single translation removes the disparity variation across a curved surface. Fitting a coordinate network to this remaining variation couples distant pixels through shared weights. An update that improves the match near a steep slope may alter a region that was already in correspondence. One can localize the updates by introducing more spatial coefficients. Yet for a fixed number of intensity observations, this also reduces the evidence available to constrain each coefficient. This trade-off motivates separating the spatial resolution of the field from the sampling density of the images.

The distinction also affects how a 3D-DIC algorithm should be evaluated. In a lateral translation, similar image shifts in both cameras can leave disparity nearly unchanged even when the reference correspondence is biased. In bending, differential shifts between cameras determine the out-of-plane component. A curved stationary specimen provides a complementary test: disparity varies across a subset even though the material is at rest. Calibration uncertainty and image acquisition also affect the inferred displacement \cite{reu,geometry,imaging}. Controlled synthetic images allow these factors to be held fixed while varying the correspondence problem \cite{balcaen}.

The question is therefore which parts of the estimator should be shared and which should depend on the geometry. We propose AutoNN-DIC, in which the same pair-specific field represents either a two-component temporal displacement or a scalar offset along a rectified epipolar line. Unlike our earlier rigid registration and KAN--MLP approach \cite{prior}, the present method fits a spatially varying initial field from sparse features. It then transfers responsibility for subpixel localization to the image data. A common residual criterion determines whether to refine the spatial basis or increase the density of observations at fixed resolution.

Our contributions are threefold. First, we integrate automatic selection of the speckled specimen into a common estimation procedure for planar tracking and stereo DIC. Second, we separate the scale of the displacement representation from the sampling of the intensity field and examine the effects of feature guidance and interpolation on both tasks. Third, we evaluate how these choices affect reference depth and material displacement separately, using controlled deformations and static projected-speckle images to identify where the two forms of evidence differ.

\section{A unified field formulation for digital image correlation}
\subsection{Principles of two-dimensional and stereo DIC}
In two-dimensional DIC, a material point imaged at $\mathbf p=(x,y)^\top$ before loading is sought at $\mathbf p'=\mathbf p+\mathbf h(\mathbf p)$ after loading, where $\mathbf h=(u,v)^\top$ is the image displacement in pixels \cite{hild,panreview}. If the speckle pattern deforms with the specimen and the local change in illumination can be approximated by a gain $a$ and an offset $b$, the reference and deformed intensities satisfy
\begin{equation}
 I^1\!\left(\mathbf p+\mathbf h(\mathbf p)\right)
 \simeq a I^0(\mathbf p)+b .
 \label{eq:brightness}
\end{equation}
Even with known $a$ and $b$, a single intensity observation cannot in general determine two displacement components. Subset DIC resolves this ambiguity by sharing a local displacement model across neighbouring pixels. For offsets $\boldsymbol\xi$ in a subset $\mathcal S$, the first-order approximation is
\begin{equation}
 \mathbf h(\mathbf p+\boldsymbol\xi)
 \simeq \mathbf h(\mathbf p)+\nabla\mathbf h(\mathbf p)\boldsymbol\xi .
 \label{eq:subset}
\end{equation}
The translation and its gradients can then be fitted by minimizing a correlation residual over $\mathcal S$ \cite{schreier,criteria}. A global formulation instead couples observations across a larger domain through common parameters \cite{besnard}. In the neural formulation adopted here, the unknowns are the parameters of a continuous coordinate function. The intensity relation in Eq.~\eqref{eq:brightness} motivates the fit; we use normalized image structure rather than explicitly estimating an illumination field \cite{prior}.

The image displacement $\mathbf h$ is a projection of material motion. For a perspective camera with focal length $f$ in pixels and principal point $(c_x,c_y)$, a point $(X,Y,Z)$ projects to $x=c_x+fX/Z$ and $y=c_y+fY/Z$. For a small displacement $(U,V,W)$ in camera coordinates, first-order expansion gives \cite{suttonplane}
\begin{equation}
 \begin{bmatrix}u\\v\end{bmatrix}
 \simeq \frac{f}{Z}
 \begin{bmatrix}1&0&-X/Z\\0&1&-Y/Z\end{bmatrix}
 \begin{bmatrix}U\\V\\W\end{bmatrix}.
 \label{eq:projection}
\end{equation}
For a frontoparallel specimen at fixed depth, $W=0$ permits direct conversion of image shifts into in-plane displacement. If $W$ is unknown, an apparent transverse shift can also arise from a change in depth. This is why accurate two-dimensional correlation alone cannot recover an arbitrary three-component displacement. Equation~\eqref{eq:projection} illustrates the ambiguity; the reconstruction below uses the full camera projections.

\begin{figure}[htbp]\centering
\includegraphics[width=.80\linewidth]{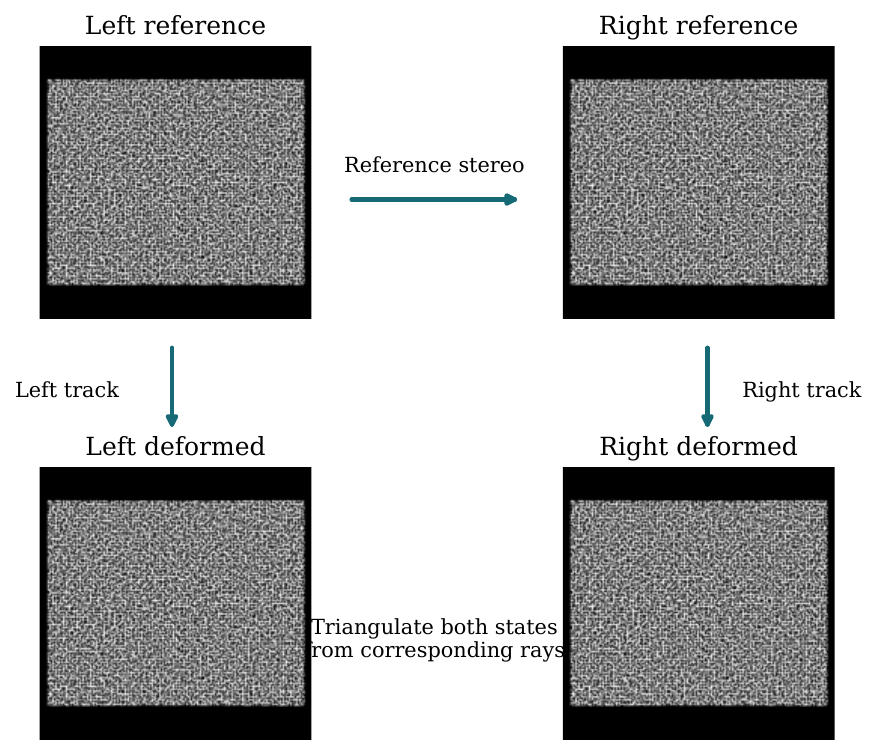}
\caption{Stereo and temporal correlation in 3D-DIC, illustrated with the bending test. The reference stereo match identifies the starting point for right-camera tracking. The two temporal fields then locate the material point after loading.}\label{fig:paths}
\end{figure}

Stereo DIC supplies a second observation of the same material point \cite{luostereo,duodic,icorr}. Let $I_c^t$ denote the image recorded by camera $c\in\{L,R\}$ at the reference ($t=0$) or deformed ($t=1$) state. In Fig.~\ref{fig:paths}, the horizontal path associates two observations at the same load, whereas each vertical path tracks the speckle pattern through loading. Their distinction can be expressed directly in terms of disparity. If $d_t=x_L^t-x_R^t$ and $u_c=x_c^1-x_c^0$ for the same material point, then
\begin{equation}
 d_1-d_0=u_L-u_R .
 \label{eq:differential}
\end{equation}
A common horizontal shift cancels in Eq.~\eqref{eq:differential}. Differential shifts instead change the disparity, provided that the two temporal tracks start at corresponding material locations. An error in the initial right location can therefore affect both the reference depth and the displacement sampled in the right view.

AutoNN-DIC estimates three fields after selecting the specimen in each view. Two vector fields describe temporal tracking, and one scalar field describes the horizontal stereo offset in the reference state. The latter determines where to evaluate the right temporal field. Triangulation before and after loading then gives the displacement of the same material point.

\subsection{Deep learning-based automatic selection of speckle regions}
A stationary patterned background can generate a strong correlation peak at zero temporal displacement. In stereo images the same background may supply many mutually consistent correspondences at the wrong depth. We therefore identify the speckled region before fitting any of the fields.

We use the promptable segmentation network SAM~3 \cite{samone,sam} to select the speckled surface rather than individual speckles. Let $\mathcal M$ denote the mask prediction after selection and morphological closing. We define
\begin{equation}
 M_c^t=\mathcal M(I_c^t), \qquad J_c^t(\mathbf p)=M_c^t(\mathbf p)\,I_c^t(\mathbf p).
 \label{eq:support}
\end{equation}
Each view has its own mask because a material point generally occupies different image coordinates in the two cameras and at the two loading states. Intersecting the four masks at the same pixel indices would discard parts of the moving specimen. Equation~\eqref{eq:support} preserves the original image coordinates and the intensities within each selected region, so the camera parameters remain unchanged.

For the synthetic stereo and motion tests we use the masked images $J_c^t$. On the physical objects we retain rectified intensities and restrict feature detection and sampling to the selected support. In either case the first-view mask is eroded with a $17\times17$ square to define the region for photometric sampling. This operation excludes a narrow border from fitting; it does not establish visibility in the second view. The standalone planar tests use unmasked images.

\subsection{Neural representation of image correspondence}\label{sec:field}
Let $I_a,I_b$ be an ordered pair. We seek a map from a pixel $\mathbf p$ of $I_a$ to its location in $I_b$. We express the common map as
\begin{equation}
 \mathbf q(\mathbf p)=\mathbf p+P_m\mathbf f(\mathbf p),\qquad
 P_2=I_2,\quad P_1=(1,0)^\mathsf T .
 \label{eq:map}
\end{equation}
For temporal tracking $m=2$, and the components of $\mathbf f$ are horizontal and vertical displacements. For a rectified reference pair $m=1$, and the scalar offset is $x_R-x_L$, the negative of the disparity used below. Each pair has its own fitted parameters. Sharing the representation does not imply that different camera views undergo the same motion.

\paragraph{Global and local support.}
A global coordinate function can convey the displacement of a distinctive feature to other parts of the image. The same coupling can hinder the fit when only one part of the surface is poorly aligned. We separate the two spatial scales by writing
\begin{equation}
 \mathbf f(\mathbf p)=g_\theta(\mathbf p)+\mathcal B_h[\mathbf C](\mathbf p).
 \label{eq:field}
\end{equation}
Here $g_\theta$ is a neural field with $m$ outputs and $\mathcal B_h$ interpolates $m$ grids of coefficients spaced $h$ pixels apart. Bicubic interpolation uses at most sixteen nearby coefficients per component. Neighbouring pixels therefore share a local representation, as in global DIC with spatial basis functions \cite{besnard}. The coefficients are estimated jointly over the image. No independent subset fit or subsequent smoothing of the depth map is performed.

\paragraph{Initialization from feature correspondences.}
We detect SIFT features \cite{lowe} inside each view and retain descriptor matches for which the nearest distance is less than 0.75 times the second nearest. In stereo only, we also require a vertical discrepancy below two pixels. Let $\mathbf a_i=P_m^\mathsf T(\mathbf q_i-\mathbf p_i)$ denote the displacement of a retained match. With $\phi_\epsilon(r)=\sqrt{r^2+\epsilon^2}$, the initial fit minimizes
\begin{equation}
 \frac{1}{mN_a}\sum_{i=1}^{N_a}\sum_{k=1}^m
 \phi_1\!\left(g_{\theta,k}(\mathbf p_i)-a_{ik}\right).
\end{equation}
We centre the coordinates at the centroid of the measurement grid and divide them by 68 pixels. Two sine-activated hidden layers of width 48 feed a linear output initialized to zero and scaled by 60 pixels. After up to 240 L-BFGS iterations we freeze the global parameters. The features set a starting configuration rather than the final measured coordinates.

\subsection{Residual-guided multiscale image correlation}
\paragraph{Local contrast and image sampling.}
A useful photometric residual should be sensitive to motion of the speckles but less sensitive to slowly varying illumination. For Gaussian smoothing $G_\sigma$ with standard deviation $\sigma$ pixels we use
\begin{equation}
 b_\sigma=G_\sigma I-G_{3\sigma}(G_\sigma I),\qquad
 T_\sigma(I)=\frac{b_\sigma}{\sqrt{G_{3\sigma}(b_\sigma^2)+0.09}} .
\end{equation}
For feature detection we scale $T_{0.7}$ by 48, add 128 and clip to eight bits. The normalized images remain floating point during photometric fitting. Define the residual on the sampled first-image pixels $\Omega$ as
\begin{equation}
 r(\mathbf p)=T_\sigma(I_b)(\mathbf q(\mathbf p))-T_\sigma(I_a)(\mathbf p).
\end{equation}
The conventional pass uses $L_I=|\Omega|^{-1}\sum_{\mathbf p\in\Omega}\phi_{0.2}(r(\mathbf p))$. For the fine-grid branch described below, we replace $r^2$ under the square root by $r^2+\|\mathbf r_g\|_2^2$, where $\mathbf r_g$ is the difference between the gradients of the two normalized images sampled at the corresponding coordinates. Gradients are computed before warping.

\paragraph{Transfer of weight from features to intensity.}
Let $A=\sum_{i,k}\phi_{0.5}(f_k(\mathbf p_i)-a_{ik})$ and let $D$ be the sum of squared unscaled second differences of $\mathbf C$ along both grid directions. For pass $\ell=0,1,2,3$ we minimize
\begin{equation}
 E_\ell=L_I+0.02(1-\ell/3)^2\,\frac{A}{mN_a}+10^{-6}D .
 \label{eq:loss}
\end{equation}
The image objective need not initially have a useful gradient at every point. Feature guidance restricts the early solutions, but is removed from the final objective so that feature localization errors are not imposed as final measurements. The initial field can still determine which local minimum is reached.

We start with zero coefficients. The first three passes use $(h,\sigma)=(64,4),(32,2),(16,1)$ in pixels, with bicubic transfer of the coefficients between grids. On the first two grids we first minimize $A+10^{-3}D$ for up to 100 iterations. Each image fit uses up to 55 L-BFGS iterations on a fixed random draw of at most 65,536 distinct locations. We use all eligible locations when fewer are available.

\paragraph{Choosing the last spatial scale.}
After the first 16~px fit, we measure the fraction of sampled locations with a substantial residual:
\begin{equation}
 \eta=\frac{1}{|\Omega|}\sum_{\mathbf p\in\Omega}
 \mathbf 1\{|r(\mathbf p)|>0.5\}.
 \label{eq:weak}
\end{equation}
For $\eta\leq0.10$ we retain the 16~px grid, use $\sigma=0.7$ and increase the observation budget to 262,144. Otherwise we use an 8~px grid, $\sigma=1$, the gradient term and up to 524,288 observations. The decision is made once per image pair, not per pixel. It changes several settings together; consequently, the branch comparison does not isolate the effect of grid spacing.

The final pass also changes how the second image is sampled. We evaluate a cubic spline representation at quarter-pixel spacing along the active coordinate directions, preserving the original pixel centres. Differentiable linear interpolation on this denser array then supplies the intensity at a continuous query coordinate. In the stereo case, only the horizontal direction requires subdivision. This operation changes the sampling of an intensity function, not the resolution of the measured scene or the number of displacement coefficients.

\subsection{Three-dimensional displacement recovery and error propagation}
Write $\mathbf{s}$ for the forward match from $L^0$ to $R^0$, and $\mathbf{h}_L,\mathbf{h}_R$ for the forward temporal matches in the two cameras. Components are in pixels on the source grid. For a material point indexed by its left reference pixel $\mathbf p$,
\begin{align}
\mathbf p_L^0&=\mathbf p, & \mathbf p_R^0&=\mathbf p+\mathbf{s}(\mathbf p),\\
\mathbf p_L^1&=\mathbf p+\mathbf h_L(\mathbf p), &
\mathbf p_R^1&=\mathbf p_R^0+\mathbf h_R(\mathbf p_R^0).
\end{align}
The argument of $\mathbf h_R$ is essential: sampling it at $\mathbf p$ would interpret a left pixel as a right pixel. No independent $L^1$--$R^1$ disparity is estimated. A reference disparity error can therefore affect both the reference triangulation and the location at which the right temporal track begins.

To recover the spatial position $\mathbf X^t$ of the tracked material point, we use the calibrated projection equations \cite{zhang,hartley}
\begin{equation}
 \lambda_c^t\tilde{\mathbf p}_c^t=P_c
 \begin{bmatrix}\mathbf X^t\\1\end{bmatrix},
 \qquad P_c=K_c[R_c\mid\mathbf t_c].
\end{equation}
Here $\tilde{\mathbf p}_c^t$ is the homogeneous image coordinate, $\lambda_c^t$ is the projective depth, and $K_c$, $R_c$ and $\mathbf t_c$ are the supplied intrinsics, rotation and translation. Denote the rows of $P_c$ by $\boldsymbol\pi_{c,j}^{\top}$. At each state, the two cameras contribute four linear equations for the homogeneous point:
\begin{equation}
\mathcal A_t=\begin{bmatrix}
x_L^t\boldsymbol\pi_{L,3}^{\top}-\boldsymbol\pi_{L,1}^{\top}\\
y_L^t\boldsymbol\pi_{L,3}^{\top}-\boldsymbol\pi_{L,2}^{\top}\\
x_R^t\boldsymbol\pi_{R,3}^{\top}-\boldsymbol\pi_{R,1}^{\top}\\
y_R^t\boldsymbol\pi_{R,3}^{\top}-\boldsymbol\pi_{R,2}^{\top}
\end{bmatrix}.
\end{equation}
The right singular vector associated with the smallest singular value supplies the homogeneous solution; division by its fourth entry gives the Euclidean point. Perturbed rays need not intersect exactly. Using the same linear triangulation and the same projection matrices for both matchers keeps the numerical reconstruction rule fixed. It does not remove a bias in their input correspondences.

Denoting this triangulation by $\mathcal T$, we obtain the three displacement components in the common reference frame:
\begin{equation}
\mathbf X^t=\mathcal T(\mathbf p_L^t,\mathbf p_R^t;P_L,P_R),\qquad
(U,V,W)^\top=\mathbf X^1-\mathbf X^0 .
\end{equation}
Depth $Z^0$ tests the reference stereo match alone; displacement tests the coupled effect of stereo and temporal matching. A small $W$ error need not imply a small $Z^0$ error if both states share a depth bias.

To quantify how the reference correspondence affects both triangulations, suppose the reference stereo estimate has a small error $\mathbf e_s$ at a fixed left reference pixel. A first-order expansion of the right deformed coordinate gives
\begin{equation}
\delta\mathbf p_R^1 \simeq
[I+\nabla\mathbf h_R(\mathbf p_R^0)]\mathbf e_s+\mathbf e_R,
\end{equation}
where $\mathbf e_R$ denotes temporal matching error at the nominal right coordinate. The first term contains the original stereo error even for uniform right-image translation; a spatially varying temporal field also multiplies it by its local gradient. The analogous left deformed coordinate has error $\mathbf e_L$ but no right-track sampling term.

For the parallel cameras used here, $Z^t=fB_{\rm cam}/(d_t-c_{x,L}+c_{x,R})$, where $B_{\rm cam}$ is the baseline. With $k_t=-(Z^t)^2/(fB_{\rm cam})$, linearization and Eq.~\eqref{eq:differential} give
\begin{equation}
\delta W \simeq (k_1-k_0)\delta d_0+k_1(\delta u_L-\delta u_R).
\end{equation}
A shared reference error can partly cancel when $Z^1$ and $Z^0$ are close and the temporal fields are nearly uniform. Differential temporal errors do not generally cancel. These expressions explain the choice of validation quantities; they are local sensitivities, not uncertainty intervals. They assume stable correspondence and do not describe a switch to another surface at an occlusion.

\section{Experimental design}
\subsection{Planar correspondence tests}
We first evaluate the vector field without segmentation or triangulation. Two $256\times256$ pairs with haze and one corresponding clear pair have prescribed two-component fields. We use the deformed-to-reference convention of the supplied fields, exclude a 20~px border and report mean endpoint error (EPE), the spatial mean of $\|\hat{\mathbf f}-\mathbf f^\star\|_2$ in pixels. We compare with stored predictions of the earlier two-dimensional method \cite{prior} where available. A second test imposes a larger inverse warp on a $1024\times1024$ random texture:
\[
 u=95+12\sin(2\pi y/1024),\qquad v=-62+9\sin(2\pi x/1024).
\]
We sample every fourth pixel after excluding a 128~px margin. For additional tests after parameter selection, we generate two independent $768\times768$ textures at twice the output resolution. One combines a $15^\circ$ rotation with a translation of $(41,-28)$ px and sinusoidal components of amplitudes 5 and 3 px. The other imposes a horizontal offset $14+6\cos(x/68)\cos(y/75)$ px. Both are evaluated over the central $480\times480$ region at 4~px intervals. The latter tests image correspondence, not calibrated depth.
\subsection{Rendering and ground truth}
The parallel virtual cameras have a 40 mm baseline, focal length 4800 px, zero distortion and $512\times512$ grayscale outputs. The left principal point is $(256,256)$ px; the right principal point is $(1216,256)$ px, corresponding to an off-axis crop. The world frame coincides with the left camera. With disparity $d=x_L-x_R$, this geometry gives $Z=192000/(d+960)$ mm. Thus $d=0$ at $Z=200$ mm is intentional, not a zero-baseline degeneracy. Near this plane a one-pixel disparity perturbation changes depth by approximately 0.208 mm to first order.

All cases share a material-attached speckle texture (seed 20261026, nominal dot diameter 4 texture pixels, nominal spacing 5). Rays intersect the prescribed surface; the renderer samples texture in material coordinates at 24 pixels/mm and averages a twice-supersampled image in each direction to obtain the final resolution. There is no added sensor noise or calibration error. Static shape tests use a sphere of radius 10.015 mm and a cylinder of radius 5 mm. The three motion tests start from a plane at $Z=200$ mm. Two impose translations of 2.5 mm along $X$ or $Z$. The bending test prescribes $U=V=0$ and $W(X)=0.6\cos^2(\pi X/20)$ mm for $|X|<10$ mm, with $X$ in mm. This is a prescribed displacement, not a mechanical four-point bending solution.

\begin{figure}[htbp]\centering
\includegraphics[width=.94\linewidth]{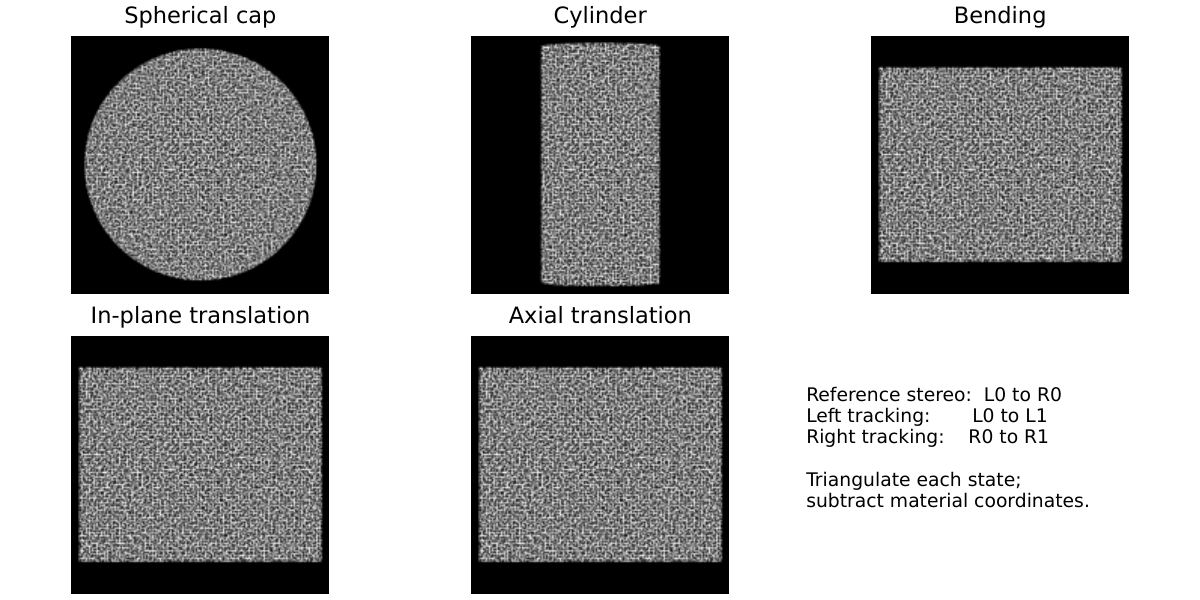}
\caption{Synthetic reference images and correspondence paths. The planar tests share a reference geometry; their deformed states differ.}\label{fig:input}
\end{figure}

\paragraph{Segmentation protocol.}
The experiments use an ordered prompt list: take the first prompt returning a detection, select its highest-confidence mask, and apply a morphological closing of size 11 pixels without subsequent erosion or dilation. In the five-scene study the first prompt is ``find the speckle area'' (threshold 0.5), followed by ``black and white speckled specimen'' (0.5). At threshold 0.2 the alternatives are ``speckled surface'', ``black and white speckled pattern'', ``rectangular specimen'' and ``white textured rectangle'', in that order. The last attempt repeats the second prompt at 0.05. Identical images may reuse their predictions. No true mask replaces an unsuccessful prediction. A separate oracle condition deliberately uses true masks to measure the effect of this preprocessing choice.

\subsection{Comparison methods and evaluation domain}\label{sec:compare}
For the G-RAFT adaptation, replicated grayscale input goes through GMA for 12 iterations. Both coarse components are smoothed with a Gaussian of standard deviation 8 px. The warped target is resampled with Lanczos interpolation, rounded to eight bits, and passed to single-channel RAFT refinement for 16 iterations. The forward residual $\mathbf r$ and coarse field $\mathbf c$ are composed as $\mathbf r(\mathbf p)+\mathbf c(\mathbf p+\mathbf r(\mathbf p))$. We use the GMA-Sintel and RAFT421 weights without updating them, extending the evaluation wrapper to return both components. G-RAFT uses the original images, not the SAM~3 blackouts. It also bypasses byte-identical pairs with zero flow, whereas the proposed matcher is evaluated on those pairs. These are pipeline comparisons, not comparisons at identical preprocessing or compute.

We prescribe the evaluation region of interest (ROI) from the renderer before examining any predictions. The left-reference grid has 12 px spacing. Each projected point must be visible in all four views, lie more than 88 px from each image border and remain inside the specimen after erosion with a $35\times35$ pixel square. The sphere additionally requires $\sqrt{X^2+Y^2}<0.75R$, and the cylinder requires $|X|<0.7R$. These tests exclude the silhouette. All pipelines use the same calibration and triangulation rule. Both neural pipelines returned finite estimates throughout each ROI. For each component $a$ we report
\[
 \mathrm{RMSE}(a)=\left[\frac{1}{N}\sum_{i=1}^{N}(\hat a_i-a_i)^2\right]^{1/2}.
\]
Here $N$ is fixed by the ROI, not by the number of matches a solver accepts. A partial field is flagged rather than used to redefine the comparison. The neural optimization seed is 42.

We ran the stereo and Lagrangian temporal correlation routines from iCorrVision-3D \cite{icorr} on the same rendered frames without SAM masking. The reference subset was 31 pixels square; stereo and temporal search windows were 151 and 171 pixels square, respectively. Normalized correlation used a 0.9 acceptance threshold. We triangulated its image coordinates with the same projection matrices as the neural estimates. This tests the correlation routines under one configuration, not every operating point of the software.

A full-ROI error requires finite estimates at every prescribed point. We neither interpolate missing values nor restrict one method to the successful matches of another. The tables flag incomplete estimates as \emph{Error}.

\subsection{Controlled ablations}
\paragraph{Field resolution and initialization.}
We compare a fixed-grid control with the same neural architecture, constant feature weight, bilinear sampling, a final grid spacing of 16~px and $\sigma=1$ against variants that change feature weighting and interpolation. We examined both 0.25 and 0.10 as thresholds for Eq.~\eqref{eq:weak} on the development images. The two additional textures were not used to choose these values. To test sensitivity to gross initialization errors, we add alternating offsets of $-64$ and $+64$ px to all retained horizontal feature offsets before fitting. A separate test perturbs the right image before feature extraction according to
\[
 I'=(0.72+0.15\sin(x/24))I+22+14\sin(y/19)+\epsilon ,
\]
rounded and clipped to eight bits, with independent Gaussian noise of standard deviation two grey levels (NumPy seed 51). We also combine the two perturbations. Segmentation masks are held fixed.

\paragraph{Specimen selection.}
A stationary patterned plane at $Z=240$~mm is placed behind the bending plate. We compare unmasked images, the known silhouette and masks from SAM~3 over the same material domain. For each treatment and motion experiment, we fit all three fields anew. The right temporal field is evaluated at the estimated right reference locations, not the analytical coordinates. We report componentwise displacement errors after triangulation. This distinguishes the complete method from a stereo-only change with fixed temporal predictions.

\section{Synthetic and planar results}
\subsection{Planar displacement and transfer to new textures}
The planar tests distinguish subpixel localization from capture of a large displacement. On the first haze pair, AutoNN-DIC more than halved the endpoint error of the earlier two-dimensional estimator. On the second pair, however, the earlier estimator was more accurate (Table~\ref{tab:planar}). Removing the haze reduced the error of AutoNN-DIC by only 0.00032~px on this pair. The difference between the two pairs therefore cannot be attributed to haze alone.

\begin{table}[htbp]\centering\small
\caption{Mean endpoint error (px). The fixed control uses a 16~px final grid, bilinear sampling and constant feature weight. A dash denotes an unavailable comparator. The last row tests scalar offset, not physical depth.}\label{tab:planar}
\begin{tabular}{lrrr}\toprule
Test & Earlier 2D DIC \cite{prior} & Fixed control & AutoNN-DIC\\\midrule
Haze 1 & 0.01429 & 0.01504 & \textbf{0.00647}\\
Haze 2 & \textbf{0.01553} & 0.03117 & 0.01745\\
Clear counterpart of Haze 2 & --- & 0.03054 & \textbf{0.01713}\\
Large nonuniform motion & --- & 0.01557 & \textbf{0.00591}\\\midrule
Rotation and deformation & --- & 0.01177 & \textbf{0.00485}\\
Undulating stereo offset & --- & 0.00612 & \textbf{0.00347}\\\bottomrule
\end{tabular}
\end{table}

The large-motion test combines a horizontal displacement of 83--107~px with a vertical displacement of $-71$ to $-53$~px. Its 95th percentile endpoint error was 0.0138~px. On the two additional textures, the errors also decreased relative to the fixed control. This comparison tests transfer to different patterns and prescribed image motions, not generalization to arbitrary cameras or speckle sizes.

\subsection{Absolute depth on curved surfaces}
\begin{figure}[htbp]\centering
\includegraphics[width=\linewidth,height=.356\textheight,keepaspectratio]{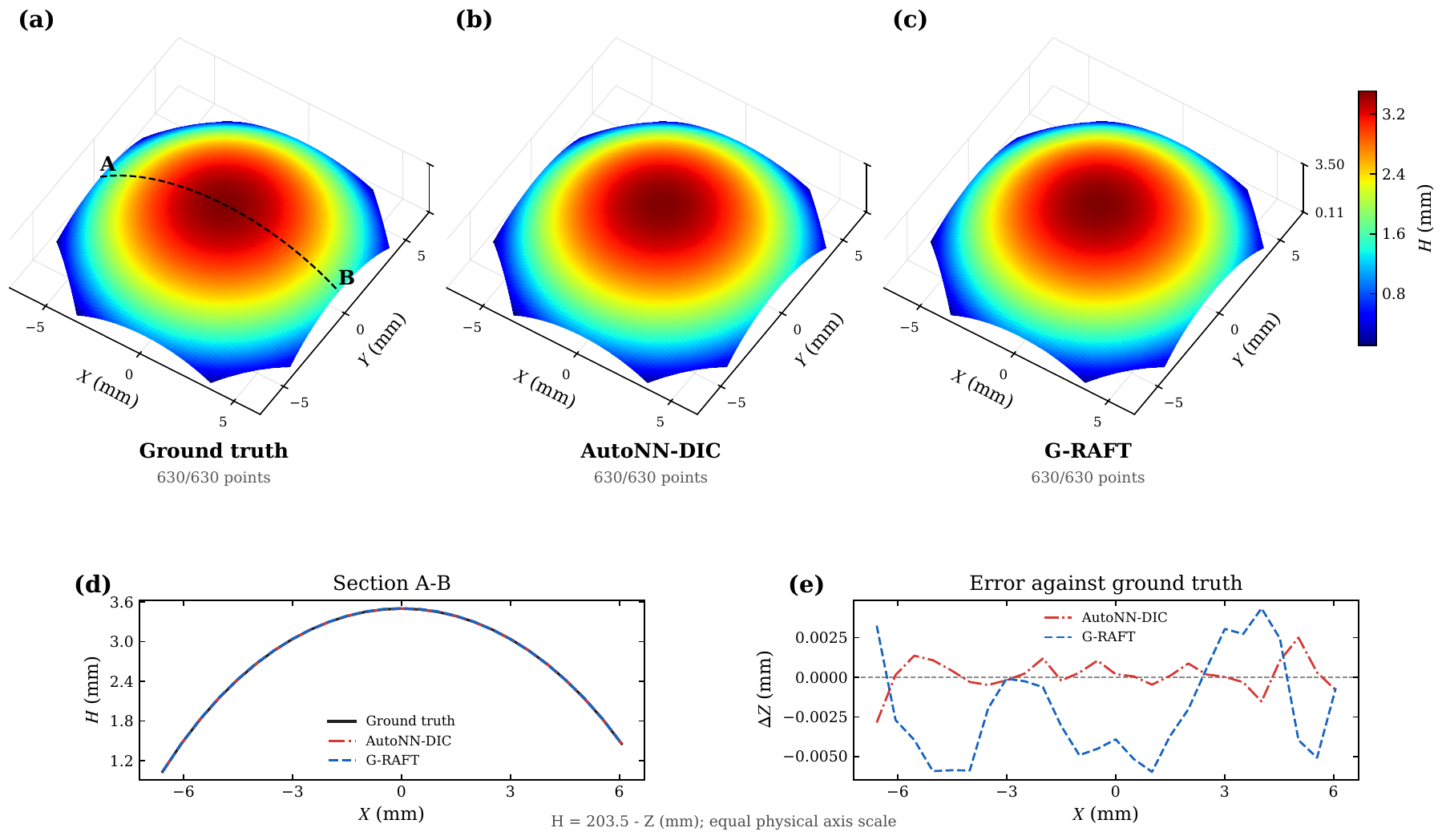}
\caption{Spherical cap: prescribed and reconstructed heights on a common scale. The lower panels show the central section A--B and signed depth error along that section.}\label{fig:sphere_surface}
\par\medskip
\includegraphics[width=\linewidth,height=.407\textheight,keepaspectratio]{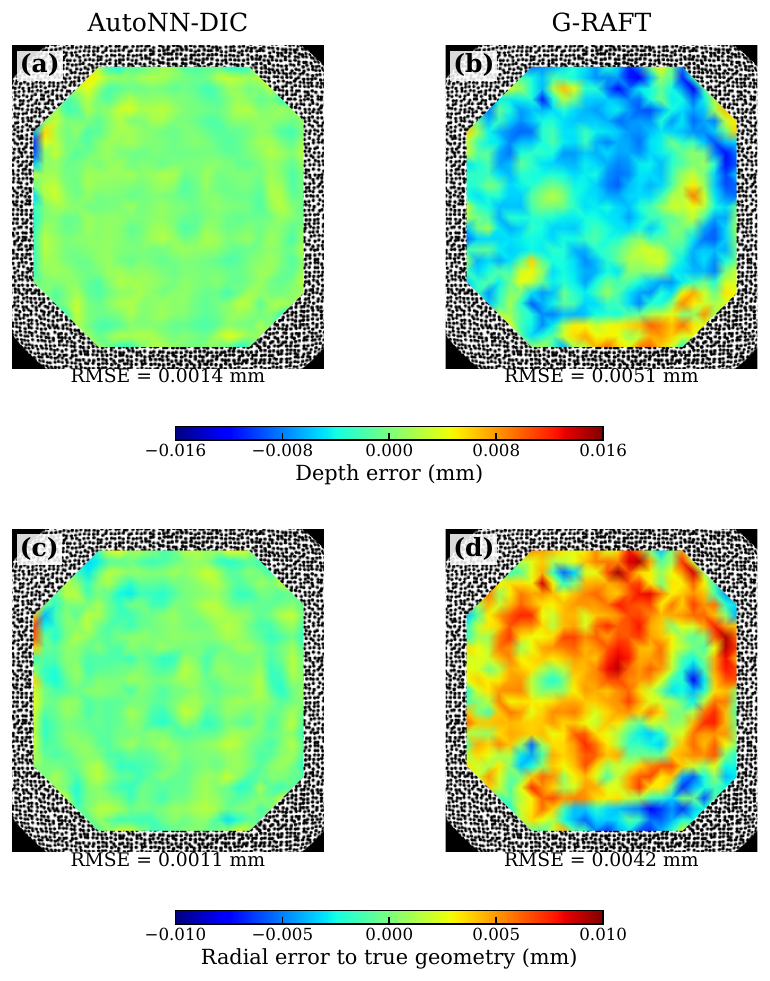}
\caption{Spherical cap: signed depth error (top) and radial deviation from the prescribed sphere centre relative to the nominal radius (bottom). Each row shares a symmetric scale across methods.}\label{fig:sphere_errors}
\end{figure}

\begin{figure}[htbp]\centering
\includegraphics[width=\linewidth,height=.31\textheight,keepaspectratio]{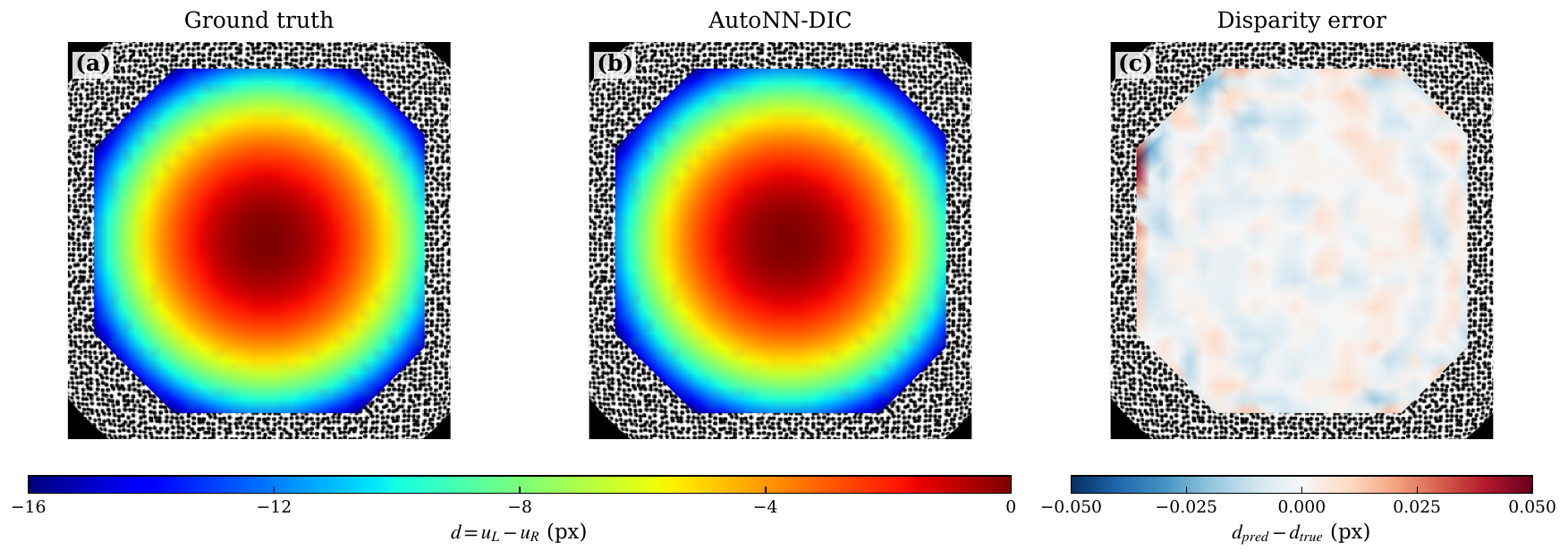}
\caption{Reference disparity on the spherical cap. The error is the measured minus the prescribed disparity.}\label{fig:sphere_disparity}
\end{figure}

\begin{figure}[htbp]\centering
\includegraphics[width=\linewidth,height=.356\textheight,keepaspectratio]{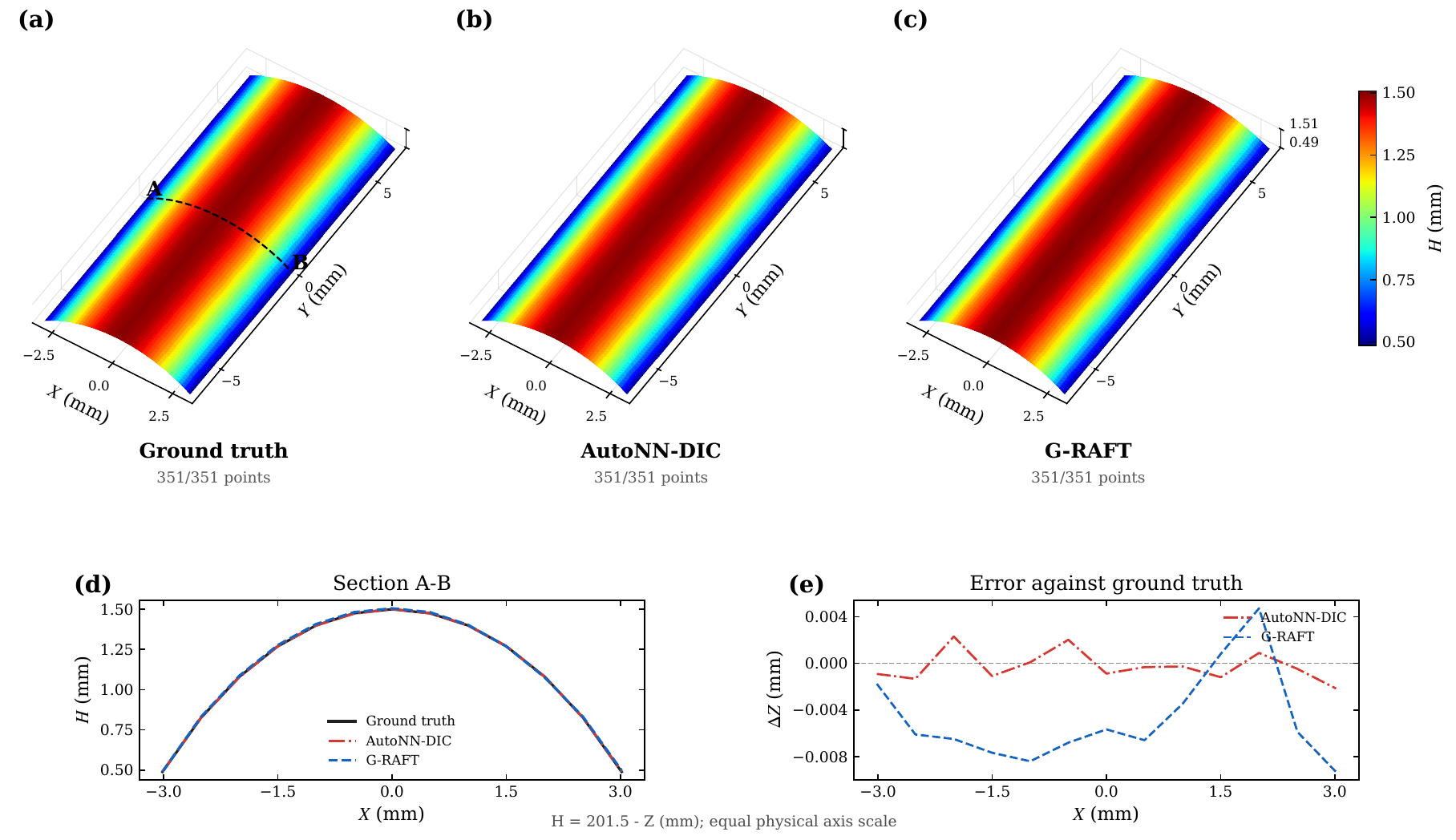}
\caption{Cylinder: prescribed and reconstructed heights on a common scale. The lower panels show the central section A--B and signed depth error along that section.}\label{fig:cylinder_surface}
\par\medskip
\includegraphics[width=\linewidth,height=.407\textheight,keepaspectratio]{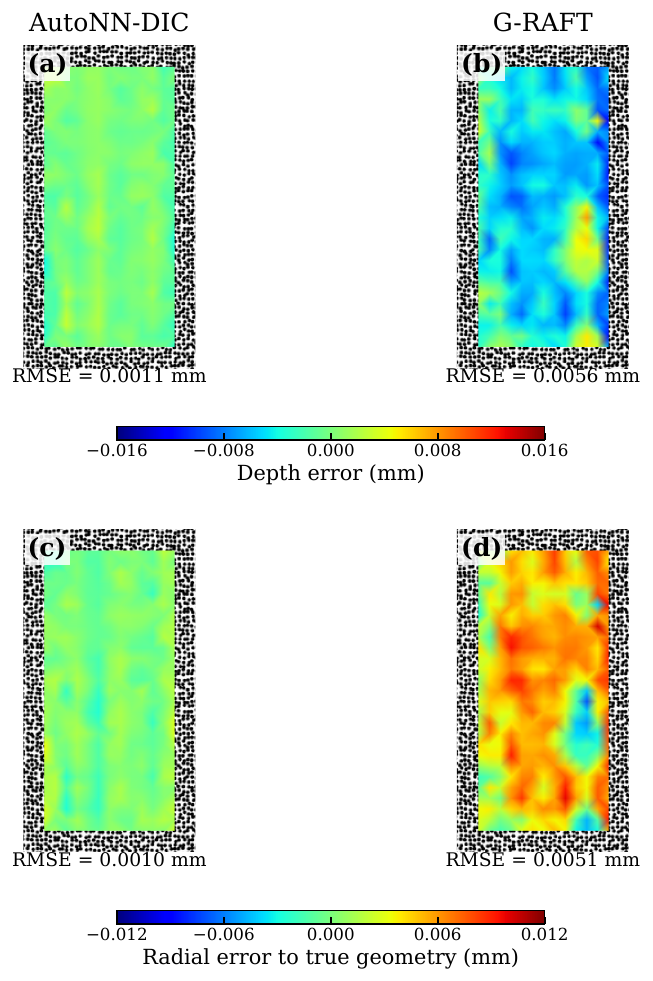}
\caption{Cylinder: signed depth error (top) and radial deviation from the prescribed cylinder axis relative to the nominal radius (bottom). Each row shares a symmetric scale across methods.}\label{fig:cylinder_errors}
\end{figure}

\begin{table}[htbp]\centering
\caption{Depth errors ($\mu$m) on the prescribed ROI. Bold indicates the lowest error for each surface and metric. Error denotes incomplete ROI coverage.}\label{tab:shape}
\begin{tabular}{llrrr}\toprule
Surface & Method & RMSE & MAE & Max. absolute\\\midrule
Sphere & AutoNN-DIC &\textbf{1.410}&\textbf{0.988}&\textbf{10.279}\\
 & G-RAFT &5.051&4.432&12.548\\
 & iCorrVision-3D &\multicolumn{3}{c}{\emph{Error}}\\\midrule
Cylinder & AutoNN-DIC &\textbf{1.140}&\textbf{0.883}&\textbf{4.076}\\
 & G-RAFT &5.580&4.973&12.170\\
 & iCorrVision-3D &\multicolumn{3}{c}{\emph{Error}}\\\bottomrule
\end{tabular}
\end{table}
Relative to G-RAFT, the depth RMSE decreased by 72\% on the spherical cap and 80\% on the cylinder (Table~\ref{tab:shape}). The largest error on the sphere remained above 10~$\mu$m for both methods. Thus even a low mean error can coexist with appreciable deviations at individual locations.
Figures~\ref{fig:sphere_surface} and~\ref{fig:cylinder_surface} compare the reconstructed profiles with the prescribed geometry. The signed depth and radial errors in Figs.~\ref{fig:sphere_errors} and~\ref{fig:cylinder_errors} distinguish displacement along the optical axis from the deviation normal to the nominal surface. Colours between adjacent sites are interpolated for display only. For the spherical cap, Fig.~\ref{fig:sphere_disparity} shows the reference disparity $d_0=x_L^0-x_R^0$ in cropped image coordinates. The effective disparity used for triangulation is $d_0+960$ px. A positive disparity error therefore gives a negative depth error at a fixed left pixel.

\subsection{Contributions of interpolation and feature guidance}
The distinction between adding spatial coefficients and sampling the image more accurately can be examined without changing the network. Table~\ref{tab:stress} holds the final grid at 16~px and the smoothing scale at 1~px for the first four configurations. The fifth row gives the selected procedure, which retained the grid and used $\sigma=0.7$ on these pairs.

\begin{table}[htbp]\centering\small
\caption{Sensitivity to the image fitting procedure. Planar columns give EPE (px) and surface columns give depth RMSE ($\mu$m). Bold denotes the minimum in each column.}\label{tab:stress}
\begin{tabular}{lrrrr}\toprule
Configuration & Haze 1 & Haze 2 & Sphere & Cylinder\\\midrule
Fixed control & 0.01504 & 0.03117 & 1.706 & 1.580\\
Decaying feature weight & 0.01524 & 0.03125 & 1.723 & 1.588\\
Spline sampling & \textbf{0.00596} & 0.01900 & 1.523 & 1.344\\
Both changes & 0.00598 & 0.01898 & 1.527 & 1.331\\
AutoNN-DIC & 0.00647 & \textbf{0.01745} & \textbf{1.410} & \textbf{1.140}\\\bottomrule
\end{tabular}
\end{table}

Spline sampling accounted for most of the improvement on the haze pairs. Decaying the feature weight alone slightly increased all four errors. Its inclusion removes a direct constraint from the final objective, but the results do not support an independent accuracy advantage. The lower smoothing scale improved the second haze pair and the curved surfaces at a small cost on the first pair.

\paragraph{Sensitivity to the initialization.}
Illumination variation and noise increased the depth RMSE to 1.430~$\mu$m on the sphere and 1.278~$\mu$m on the cylinder. Deliberately corrupting every feature offset caused both reconstructions to fail: RMSE reached 8.40 and 9.01~mm, respectively. Combining feature corruption with the lighting perturbation produced errors of 8.27 and 8.37~mm. Removing the feature term in the final pass cannot guarantee escape from the initial basin. This failure differs from large coherent motion, for which the feature offsets can still be mutually consistent.

\subsection{Three-component displacement}
\begin{table}[htbp]\centering
\caption{Displacement RMSE over the selected ROI ($\mu$m). Bold indicates the lowest resolved error per component. A dash denotes an error below $10^{-6}\,\mu$m; no method is ranked below that threshold. \emph{Error} has the same meaning as in Table~\ref{tab:shape}.}\label{tab:motion}
\begin{tabular}{llrrr}\toprule
Case & Method & $U$ & $V$ & $W$\\\midrule
Lateral translation & AutoNN-DIC & \textbf{0.02365} & \textbf{0.01368} & ---\\
 & G-RAFT & 0.457 & 0.520 & ---\\
 & iCorrVision-3D & 0.196 & 0.197 & ---\\\midrule
Axial translation & AutoNN-DIC & \textbf{0.162} & \textbf{0.157} & \textbf{0.852}\\
 & G-RAFT & 0.640 & 0.837 & 4.597\\
 & iCorrVision-3D & \multicolumn{3}{c}{\emph{Error}}\\\midrule
Bending & AutoNN-DIC & \textbf{0.130} & \textbf{0.124} & \textbf{0.941}\\
 & G-RAFT & 0.595 & 0.565 & 3.524\\
 & iCorrVision-3D & \multicolumn{3}{c}{\emph{Error}}\\\bottomrule
\end{tabular}
\end{table}
All three motion tests begin with the plane at 200~mm. The fitted reference offset was zero to numerical precision. After sampling the right temporal field at the estimated reference coordinates, the measured displacement therefore depends mainly on the two temporal fields (Table~\ref{tab:motion}). These tests cannot establish whether the same accuracy would hold on a moving curved surface.

In lateral translation a common shift in the two views cancels from disparity. Axial translation changes image scale, so the matcher must resolve spatially varying residuals even when every material point undergoes the same $W$. In this case the out-of-plane RMSE was 0.852~$\mu$m for AutoNN-DIC and 4.597~$\mu$m for G-RAFT (Table~\ref{tab:motion}).

Bending separates in-plane leakage from out-of-plane recovery. Its peak displacement is 600 micrometres, but its lateral components vanish everywhere. The proposed method yields smaller RMSE in all three components on this field; its $W$ RMSE is about 0.16\% of the imposed peak. This normalization is by peak displacement, not a pointwise relative error near locations where the true displacement approaches zero.

The iCorrVision-3D implementation returned a complete field for lateral translation only. For the remaining four scenes, the reported failure concerns coverage under the specified subset and search settings. It does not rank the errors of the matches that were returned.

\begin{figure}[htbp]\centering
\includegraphics[width=\linewidth,height=.409\textheight,keepaspectratio]{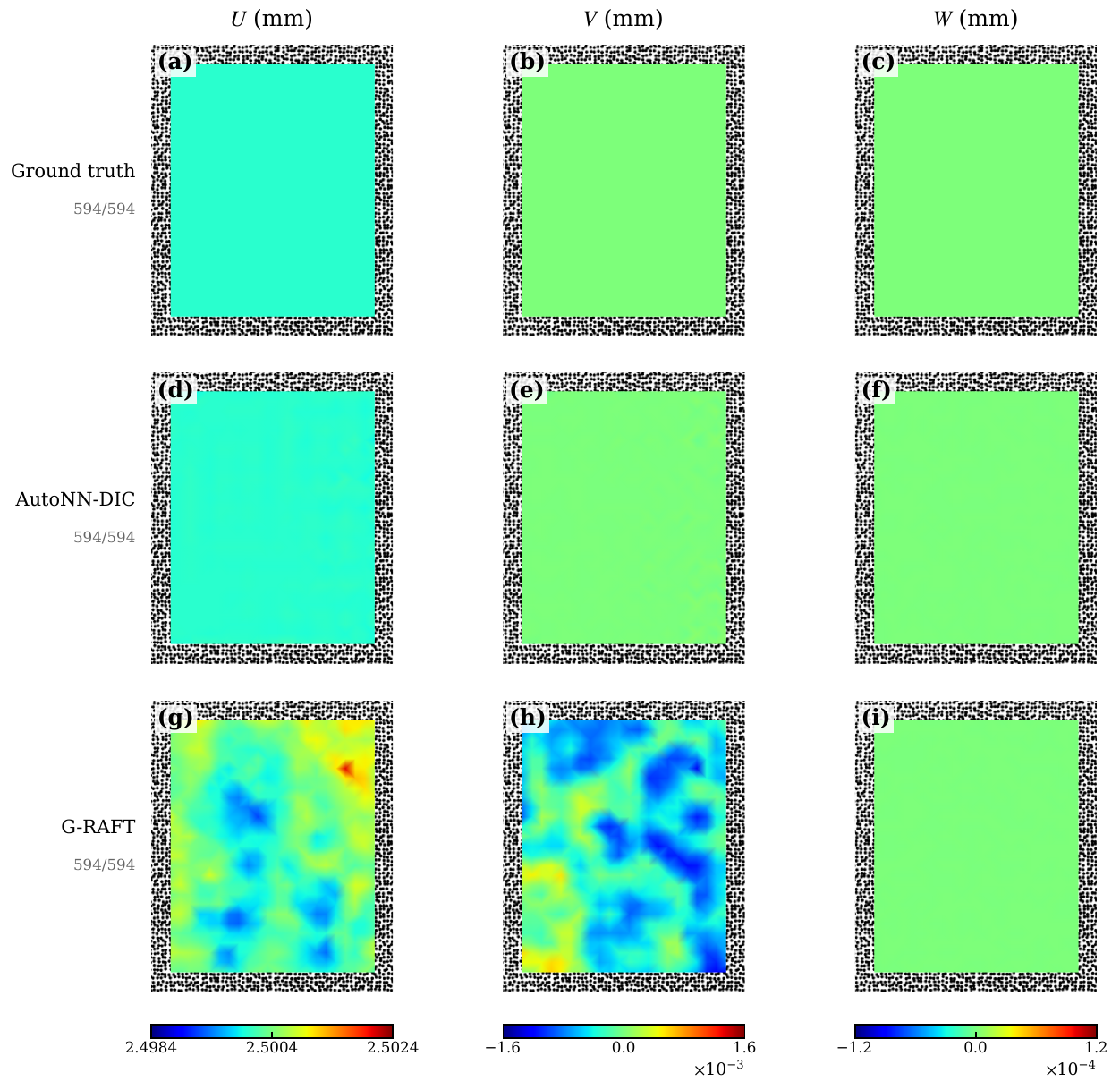}
\caption{Lateral translation: prescribed and measured $U$, $V$ and $W$ fields (mm). The colour scale is shared within each column.}\label{fig:translation_x_displacements}
\par\medskip
\includegraphics[width=\linewidth,height=.34\textheight,keepaspectratio]{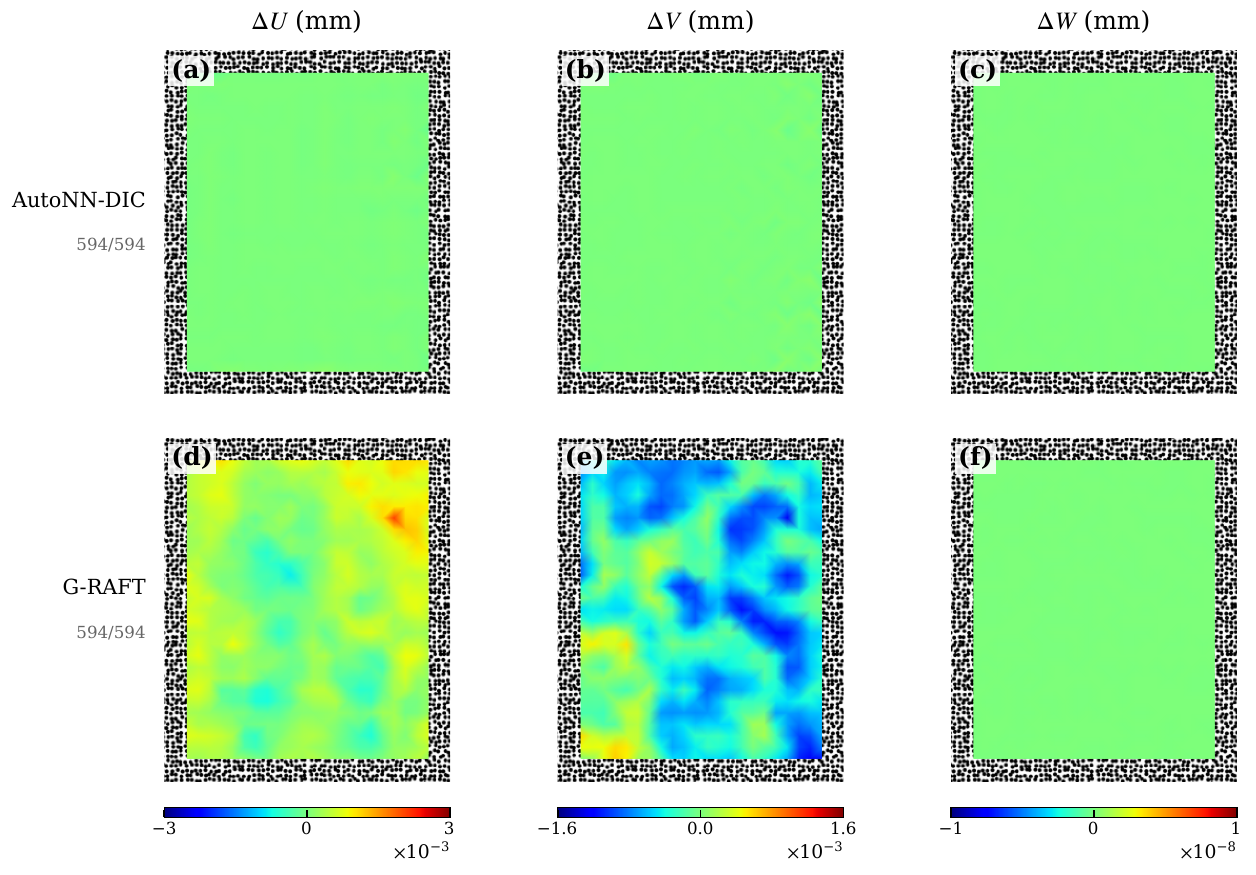}
\caption{Lateral translation: component errors relative to the prescribed motion (mm). A separate symmetric scale for each component resolves leakage in the nominally stationary directions.}\label{fig:translation_x-err}
\end{figure}

\begin{figure}[htbp]\centering
\includegraphics[width=\linewidth,height=.409\textheight,keepaspectratio]{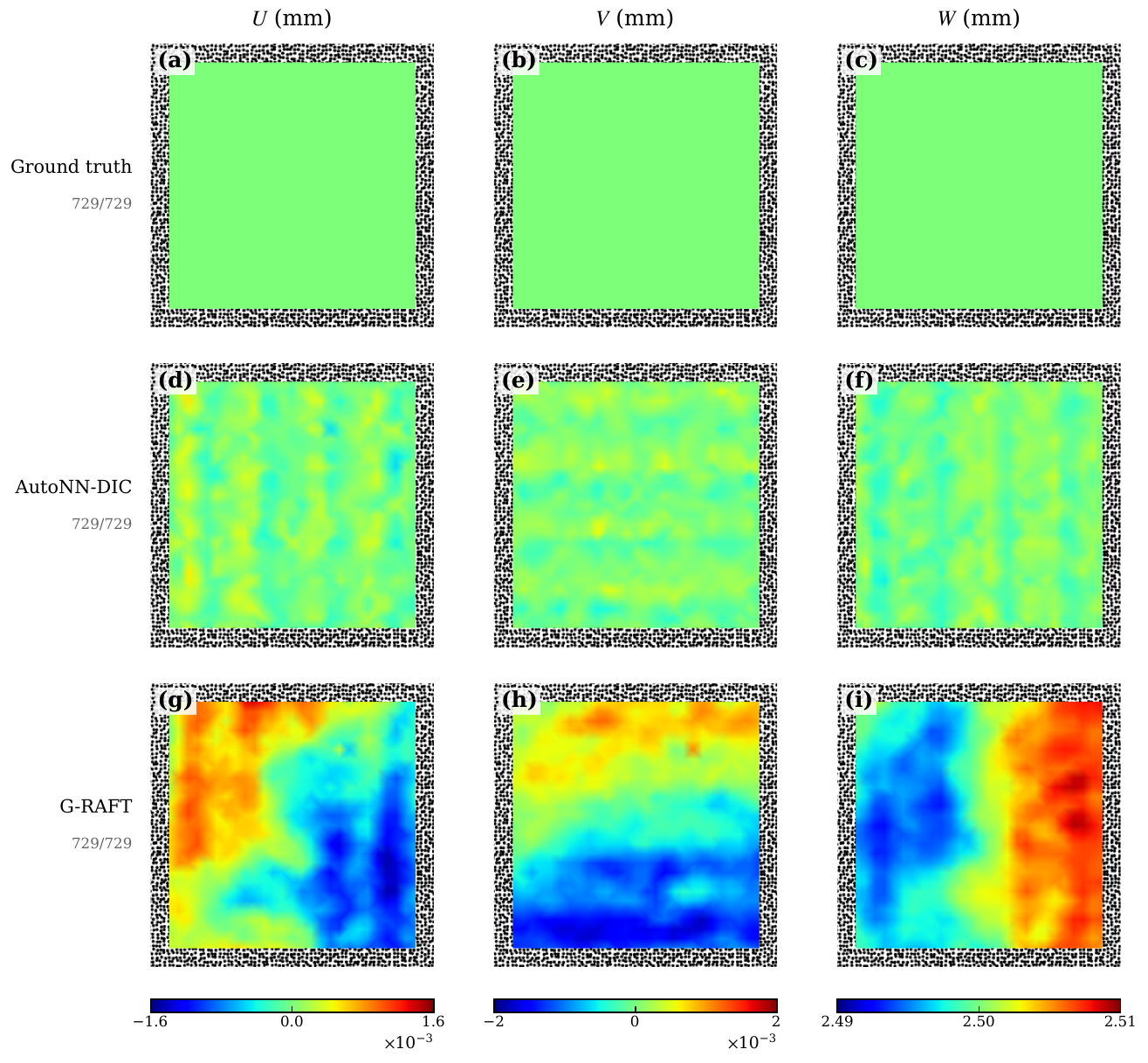}
\caption{Axial translation: prescribed and measured $U$, $V$ and $W$ fields (mm). The colour scale is shared within each column.}\label{fig:translation_z_displacements}
\par\medskip
\includegraphics[width=\linewidth,height=.34\textheight,keepaspectratio]{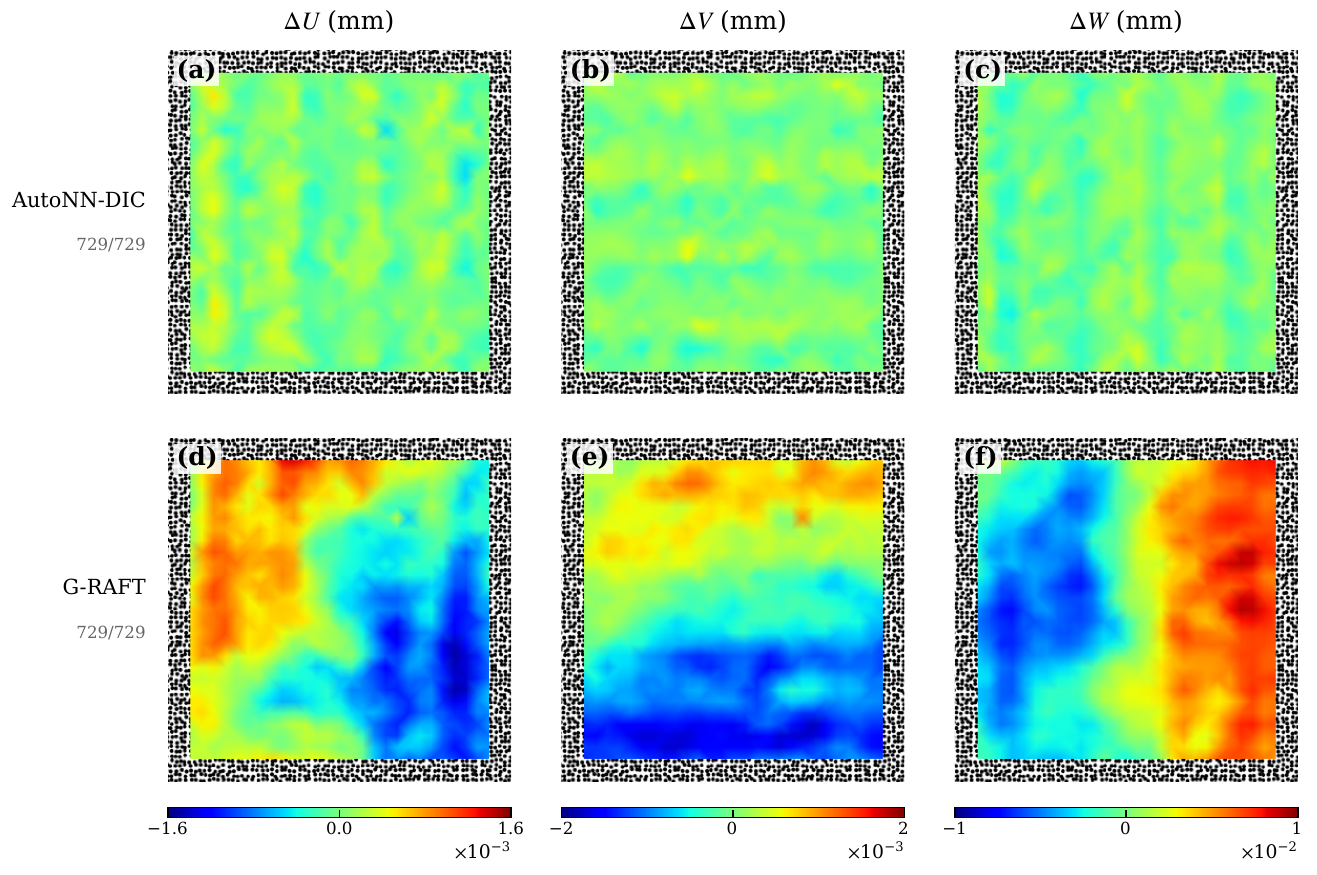}
\caption{Axial translation: component errors relative to the prescribed motion (mm). A separate symmetric scale for each component resolves leakage in the nominally stationary directions.}\label{fig:translation_z-err}
\end{figure}

\begin{figure}[htbp]\centering
\includegraphics[width=\linewidth,height=.44\textheight,keepaspectratio]{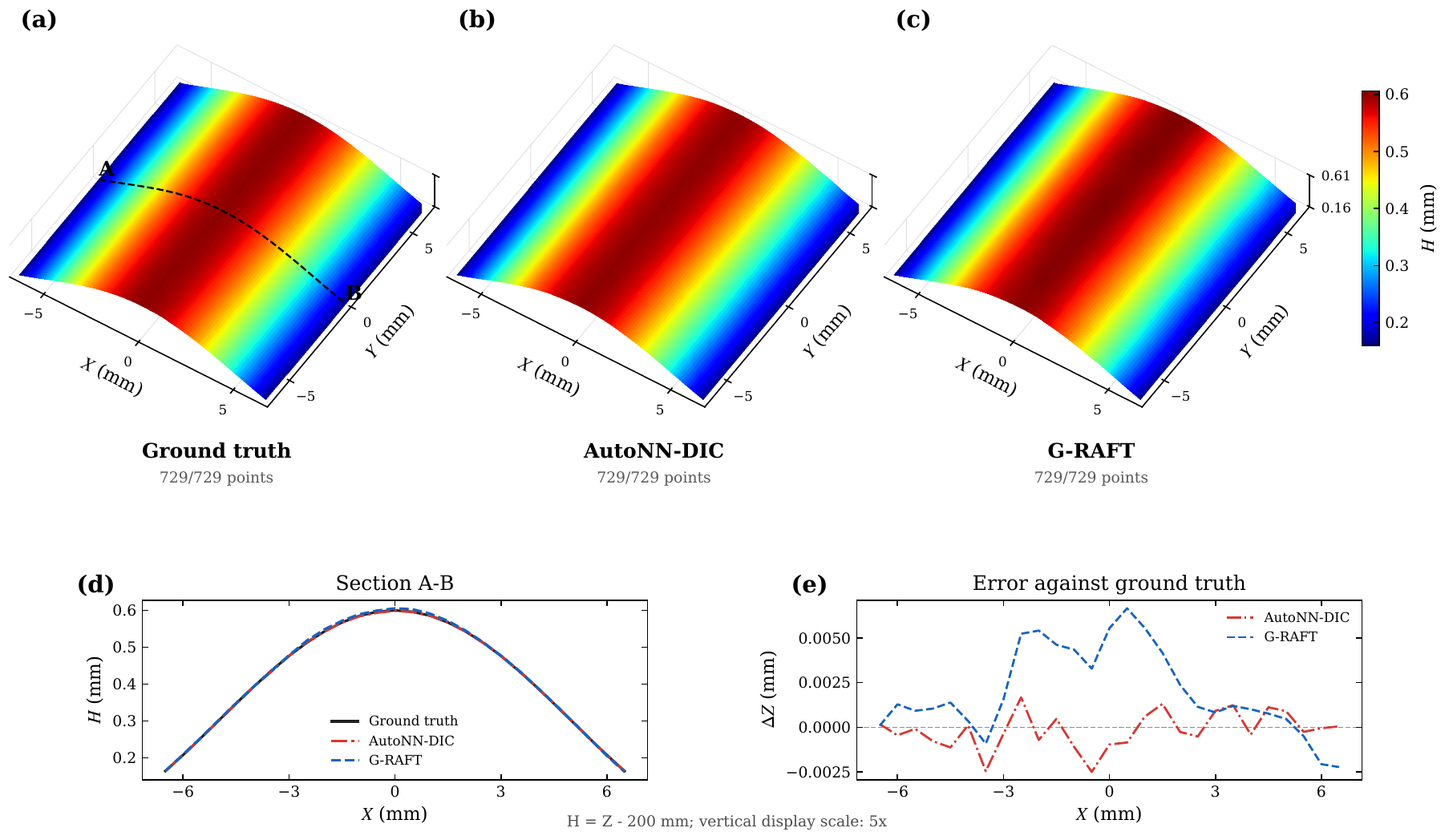}
\caption{Deformed plate, displayed at fivefold vertical magnification. Heights and A--B section labels remain in physical mm; section errors are not magnified numerically.}\label{fig:bending}
\par\medskip
\includegraphics[width=\linewidth,height=.31\textheight,keepaspectratio]{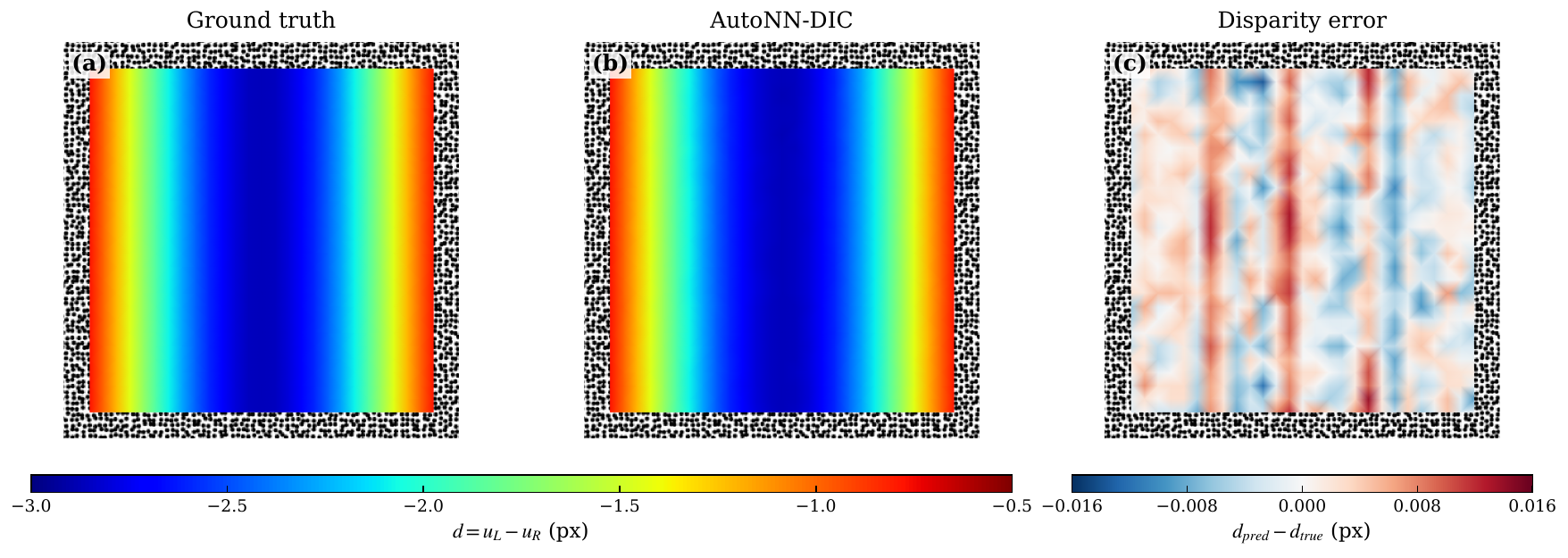}
\caption{Deformed disparity in bending, plotted at the initial left-image coordinates. Negative values correspond to increasing depth relative to the initial plane.}\label{fig:bending_disparity}
\end{figure}

\begin{figure}[htbp]\centering
\includegraphics[width=\linewidth,height=.409\textheight,keepaspectratio]{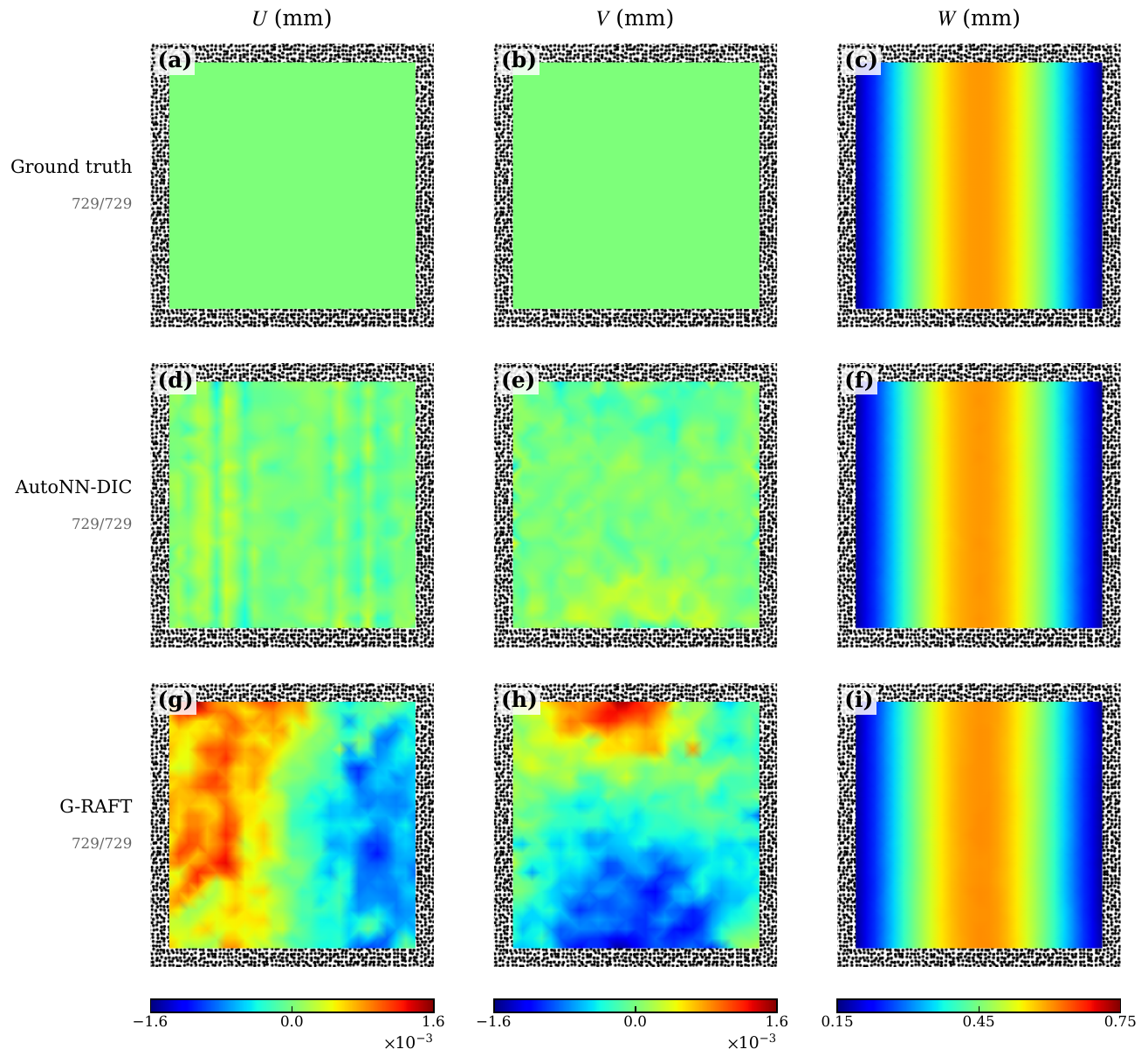}
\caption{Nonuniform bending: prescribed and measured $U$, $V$ and $W$ fields (mm). The colour scale is shared within each column.}\label{fig:bending_displacements}
\par\medskip
\includegraphics[width=\linewidth,height=.34\textheight,keepaspectratio]{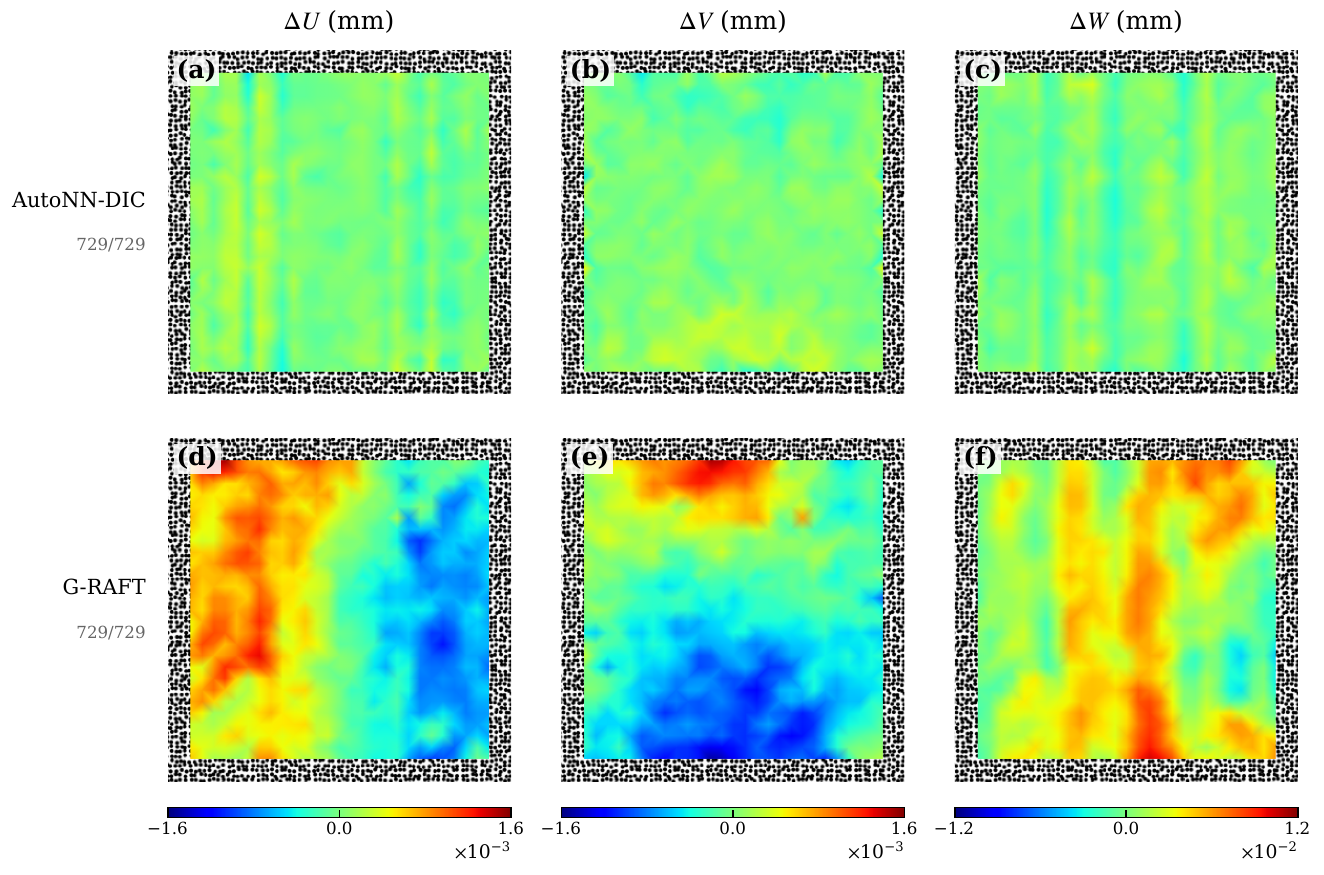}
\caption{Nonuniform bending: component errors relative to the prescribed motion (mm). A separate symmetric scale for each component resolves leakage in the nominally stationary directions.}\label{fig:bending-err}
\end{figure}

\paragraph{Lateral translation.}
A 2.5 mm in-plane translation at 24 pixels/mm imposes a 60 px shift. This test changes material position without changing surface depth. A good fit must recover the horizontal shift without introducing transverse displacement. Over the selected ROI the transverse RMSE is 0.01368 micrometres for AutoNN-DIC and 0.520 micrometres for G-RAFT. Depth is a poor discriminator in this particular test because a common horizontal tracking bias cancels from disparity. Moreover, an integer shift avoids fractional-pixel resampling effects; this result is not a subpixel translation sweep. Figure~\ref{fig:translation_x-err} shows departures from the prescribed uniform field.
Figure~\ref{fig:translation_x_displacements} compares the three components on a common reference grid.
\paragraph{Axial translation.}
In the axial test the same plane moves from 200 to 202.5 mm. Unlike lateral translation, this motion changes disparity: the expected final disparity is approximately -11.85 px. The recovered axial displacement should be uniform even though the two image-plane tracks vary with position. The reference plane has zero raw disparity by construction; this result concentrates on tracking the change of state rather than estimating a difficult initial surface. Figure~\ref{fig:translation_z-err} shows departures from the prescribed uniform field.
Figure~\ref{fig:translation_z_displacements} compares the three components on a common reference grid.
\paragraph{Nonuniform bending.}
The centre of the plate rises by 0.6 mm while the displacement decreases towards its lateral boundaries. A constant depth offset can therefore pass neither the section test nor the full-field test. The smaller transverse errors in Table~\ref{tab:motion} are an independent check: a visually convincing deflection profile could otherwise conceal spurious in-plane motion. No load, stiffness or strain was inferred. Figure~\ref{fig:bending} shows the reconstructed deflection. The corresponding disparity in Fig.~\ref{fig:bending_disparity} is computed from the two temporal tracks using Eq.~\eqref{eq:differential}, not by independently matching the deformed stereo pair. The initial plane has $d_0=0$, so the negative disparity near the centre directly reflects the difference between the two horizontal image displacements. Figure~\ref{fig:bending-err} shows the resulting component errors.

To separate the effect of stereo estimation from that of temporal tracking, we also triangulated the new reference matches with the stored temporal fields of the earlier two-dimensional estimator. The bending and axial RMSEs in $W$ were then 1.634 and 1.577~$\mu$m, respectively. Refitting both temporal fields reduced these to 0.941 and 0.852~$\mu$m. This benefit was not uniform: in the integer translation test the earlier fields gave $U$ and $V$ errors of 0.00623 and 0.00660~$\mu$m, both lower than the corresponding values in Table~\ref{tab:motion}.
Figure~\ref{fig:bending_displacements} compares the three components on a common reference grid.
\subsection{Influence of background texture and specimen masking}
\begin{figure}[htbp]\centering
\includegraphics[width=.74\linewidth]{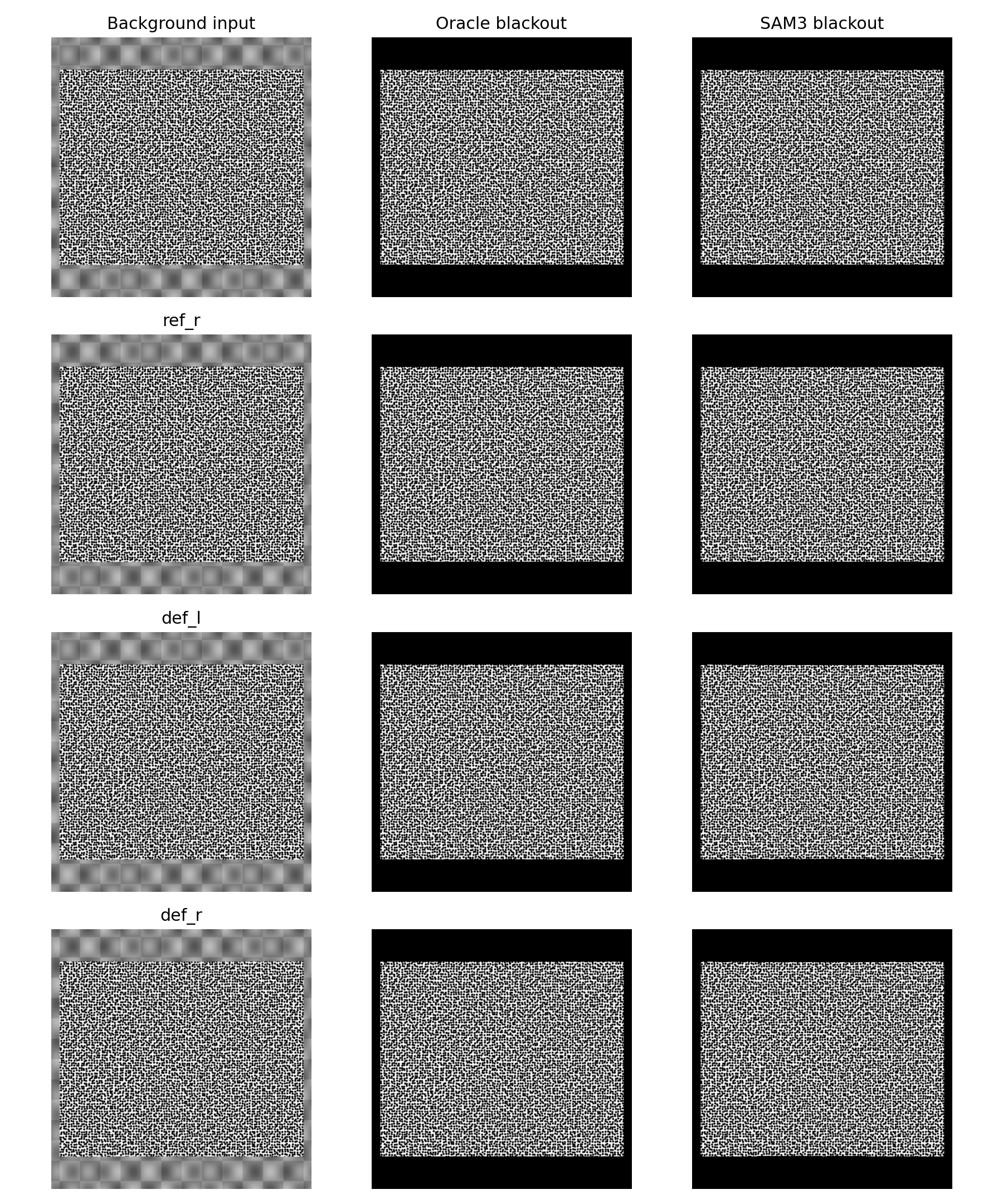}
\caption{Rendered textured-background test and specimen-mask preprocessing. The known support is available because the scene is synthetic; it is used as an oracle control, not as input to SAM~3.}\label{fig:mask}
\end{figure}

The initial prompt, \emph{find the speckle area}, produced no detection at a confidence threshold of 0.5 in any of the four frames. The second prompt, \emph{black and white speckled specimen}, returned a mask in every frame (Fig.~\ref{fig:mask}). The intersection-over-union with the known silhouette ranged from 0.9967 to 0.9982. The following results therefore describe the ordered prompt procedure, not the first prompt alone.

\begin{table}[htbp]\centering
\caption{Textured-background bending ablation, over the selected ROI. Component RMSE in micrometres.}\label{tab:mask}
\begin{tabular}{lrrr}\toprule Input treatment&$U$&$V$&$W$\\\midrule
Unmodified&\textbf{0.1308}&\textbf{0.1228}&1.007\\
Known silhouette&0.1332&0.1238&\textbf{0.951}\\
Predicted SAM~3 silhouette&0.1329&0.1244&0.955\\\bottomrule
\end{tabular}
\end{table}
Automatic selection reduced the out-of-plane RMSE by 5.1\% relative to the unmasked images, bringing it within 0.005~$\mu$m of the known-mask result (Table~\ref{tab:mask}). The unmasked fit yielded slightly smaller in-plane errors. On this specimen the principal benefit of segmentation is therefore the automatic definition of the measurement region, with a modest improvement in the out-of-plane component.

\begin{figure}[htbp]\centering
\includegraphics[width=\linewidth,height=.44\textheight,keepaspectratio]{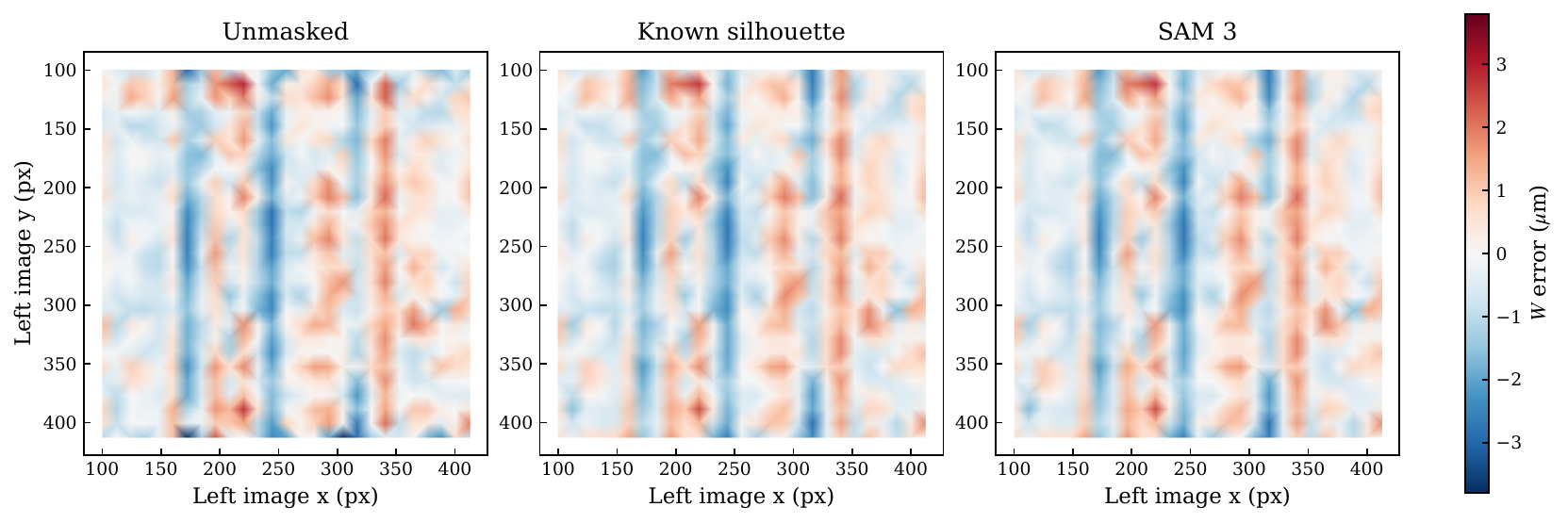}
\caption{Signed out-of-plane error for the three preprocessing conditions on the patterned-background bending case. All conditions are evaluated at the same material points.}
\end{figure}
\subsection{Radial distribution of depth errors}
We repeat the comparison on nested material domains $\rho<q$, defining $\rho=\sqrt{X^2+Y^2}/R$ on the sphere and $\rho=|X|/R$ on the cylinder. The first cutoff on each surface is the original ROI. The field estimator uses no radius or surface geometry.
\begin{table}[htbp]\centering
\caption{Depth RMSE ($\mu$m) on nested domains, without refitting. Bold denotes the minimum at displayed precision.}\label{tab:interior}
\begin{tabular}{lrrr}\toprule
Surface & $q$ & AutoNN-DIC & G-RAFT\\\midrule
Sphere &0.75&\textbf{1.410}&5.051\\
 &0.65&\textbf{1.019}&5.059\\
 &0.55&\textbf{0.939}&4.790\\
 &0.45&\textbf{0.821}&4.545\\\midrule
Cylinder &0.70&\textbf{1.140}&5.580\\
 &0.60&\textbf{0.952}&5.331\\
 &0.50&\textbf{0.913}&5.300\\
 &0.40&\textbf{0.844}&5.475\\\bottomrule
\end{tabular}
\end{table}
Restricting the spherical region from $q=0.75$ to $q=0.45$ reduced the depth RMSE by 42\%. The corresponding reduction on the cylinder was 26\%. Each comparison uses a single fitted field, so the change reflects the spatial distribution of the errors. The full prescribed regions remain the basis for Table~\ref{tab:shape}.

\section{Stereo reconstruction under projected speckle illumination}\label{sec:real}
The spherical cap experiment showed that a local disparity model can recover depth accurately even when disparity varies appreciably across a subset. On a physical surface, however, foreshortening changes the apparent size and spacing of the speckles, and the two cameras may see different parts of the same subset. We examined how AutoNN-DIC and G-RAFT \cite{graft} respond to these conditions using four stereo pairs from SPPData. The two spheres provide a physical counterpart to the simulated cap. The ring introduces an inner boundary, while the hand and sculpted head combine smooth regions with abrupt changes in surface orientation. The pattern was projected onto stationary objects. These images therefore test stereo correspondence without the additional assumption that the speckles remain attached to material points during motion.

\subsection{Stereo matching and evaluation}
Both methods processed the same $4096\times3000$ image pairs. For G-RAFT we used the pretrained GMA-Sintel and RAFT421 weights and the iteration counts of Section~\ref{sec:compare}. We estimated the coarse field on a common bounding box around the illuminated regions of both views, with the longer dimension limited to 768 pixels, then refined it at native resolution in overlapping $512\times512$ windows with a stride of 384 pixels. Hann weighting blended the overlapping residuals. No epipolar correction was applied to G-RAFT.

For AutoNN-DIC we rectified the two views on a $3072\times1792$ canvas at half focal scale, centring the right view by the median offset of matched SIFT features. We then extracted features in the rectified images and fitted the same scalar field as in Section~\ref{sec:field}. The grid and smoothing scales are in rectified pixels. We mapped the two coordinates back to their respective sensor images before triangulation. The stereo fit thus used reduced focal scale even though the diagnostics below use native pixels.

We reused the previously segmented head masks and used a detection threshold of 0.05 for the spheres and ring. On the hand, segmentation identified only small fragments. We instead thresholded intensities at five grey levels after Gaussian smoothing with a $21\times21$ kernel. The hand therefore tests the correspondence method but not automatic specimen selection.

We used a fixed common ROI on a 12-pixel grid in the rectified left view, retaining the support used for the earlier pipeline comparison. We required complete image patches, finite projections and positive depths in both views. At these common locations we measured zero-mean normalized cross-correlation (ZNCC) on $17\times17$ native patches centred at the matches, and the root mean square reprojection residual over the two cameras. Neither statistic was used to remove points.

\begin{table}[htbp]
\centering\small
\caption{Stereo correspondence on real objects. ZNCC denotes the median patch correlation. $e_{50}$ and $e_{90}$ are the median and 90th percentile of the reprojection residual in pixels. Bold indicates the higher ZNCC or lower residual for each object.}\label{tab:real}
\begin{tabular}{lrrrrrr}
\toprule
&\multicolumn{3}{c}{AutoNN-DIC}&\multicolumn{3}{c}{G-RAFT}\\
\cmidrule(lr){2-4}\cmidrule(lr){5-7}
Object & ZNCC & $e_{50}$ & $e_{90}$ & ZNCC & $e_{50}$ & $e_{90}$\\
\midrule
Head & 0.733 & \textbf{0.883} & \textbf{0.885} & \textbf{0.741} & 0.946 & 1.818\\
Hand & 0.885 & 1.014 & \textbf{1.017} & 0.885 & \textbf{0.911} & 1.267\\
Spheres & 0.805 & 0.822 & \textbf{0.824} & \textbf{0.810} & \textbf{0.751} & 1.061\\
Ring & 0.942 & 0.888 & \textbf{0.889} & \textbf{0.951} & \textbf{0.871} & 1.014\\
\bottomrule
\end{tabular}
\end{table}

\begin{figure}[htbp]
\centering
\includegraphics[width=.94\linewidth,height=.63\textheight,keepaspectratio]{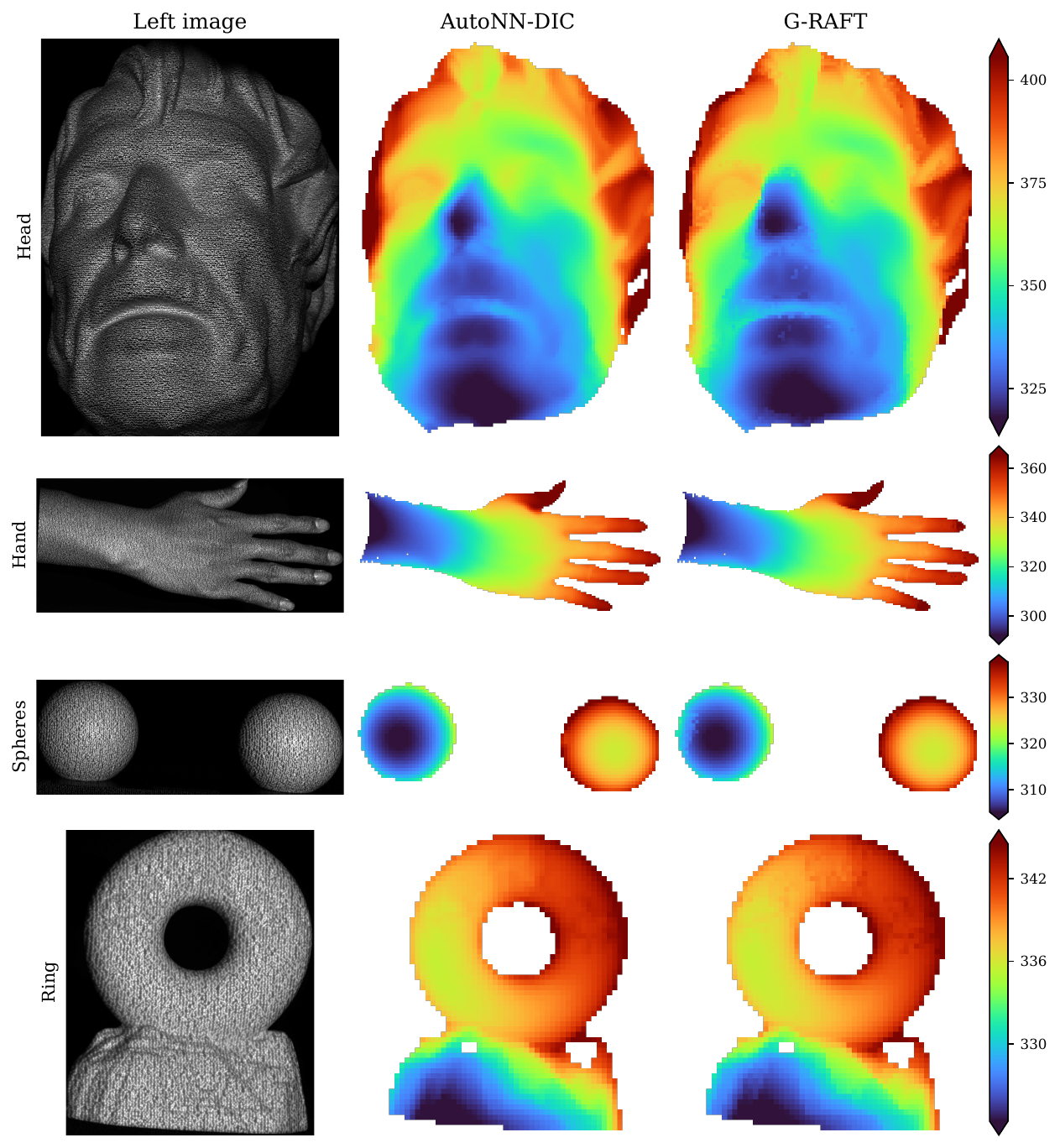}
\caption{Stereo reconstruction with AutoNN-DIC and G-RAFT. Each rectified left image is shown alongside the two depth maps at identical locations, without surface smoothing. The colour scale in each row spans the pooled 2nd to 98th depth percentiles in calibration units.}\label{fig:real}
\end{figure}

\subsection{Influence of surface geometry on correspondence}
Both methods recover the depth gradient from wrist to fingertips and the inner contour of the ring (Fig.~\ref{fig:real}). Their median correlations differ by less than 0.01 on each of the four objects (Table~\ref{tab:real}). The hand values agree at the reported precision. On the other objects G-RAFT gives the larger median.

The head gave the largest fraction of weak residuals among the four objects ($\eta=0.199$). Lowering the branch threshold from 0.25 to 0.10 activated the fine grid and increased its median correlation from 0.705 to 0.733. The tenth percentile increased from 0.006 to 0.077 but remained below 0.132 for G-RAFT. Thus similar median scores and smooth profiles can obscure substantial differences among the least consistent matches.

\section{Discussion}
\paragraph{Localization and spatial resolution.}
The improvement on the planar pairs and synthetic surfaces came mainly from changing how intensities are sampled between pixels. The spatial basis was unchanged for these pairs. By contrast, the head benefited from additional local degrees of freedom together with gradient information and a larger observation budget. The residual threshold is an empirical criterion for this combined change. It does not distinguish model error from occlusion or an incorrect match. A change in illumination or texture could also trigger the branch.

\paragraph{Why motion and shape tests are complementary.}
The scalar stereo field and the two temporal vector fields have different routes to the measured depth change. A shared disparity bias can partially cancel between load states, whereas differential temporal errors act directly on $W$. This distinction explains why a plane moving axially tests the temporal fields even when its initial stereo correspondence is trivial. The curved specimens test absolute depth but do not establish how well a steep surface can be tracked as it moves.

Foreground selection addresses a different failure mechanism. It prevents much of the static background texture from competing with specimen texture in the image objective. In one patterned-background test it approaches the known-mask result. It cannot create a correspondence in an occluded region. The favourable coverage of the geometrically selected grid is not a result on the complete silhouette. Similarly, comparison with unmasked G-RAFT assesses the stated pipelines; it does not isolate the neural architecture or show that G-RAFT would not benefit from the same foreground selection.

\paragraph{What the real images can establish.}
At a silhouette, texture visible to one camera may be absent in the other. Coupling neighbouring estimates can produce a smooth continuation into this region even where the data provide little support. In addition, the epipolar constraint directly limits transverse disagreement. It does not prevent an incorrect match along the line, precisely the direction in which disparity determines depth. This explains why the ordering by reprojection residual can differ from that by patch correlation. Neither replaces an independent reference surface.

\paragraph{Limitations.}
The primary simulations share a texture and an ideal calibration. The two additional patterns test only prescribed image mappings. The grid settings and residual threshold were selected using the reported development scenes, and no independent physical surface standard was available. A moving curved specimen with independently measured displacements would test the interaction between the reference disparity gradient, visibility and tracking error. Neighbouring estimates from a shared continuous field are not independent experimental replicates.

\section{Conclusion}
AutoNN-DIC uses the same field representation to estimate two-dimensional image motion and rectified stereo correspondence. Separating the neural trend from local coefficients allows image sampling to be refined without necessarily adding spatial degrees of freedom. The simulated sphere and cylinder yielded depth RMSEs of 1.41 and 1.14~$\mu$m. With both temporal fields refitted, bending and axial translation yielded out-of-plane RMSEs of 0.94 and 0.85~$\mu$m. The integer translation and haze tests show that these improvements do not extend to every displacement field. On static physical objects, image agreement improved on the most difficult pair after residual-guided refinement. Reliable initialization and independent validation on moving curved surfaces remain necessary before extending the accuracy claims to physical displacement measurements.


\begin{thebibliography}{99}
\bibitem{hild} F. Hild and S. Roux, Digital image correlation: from displacement measurement to identification of elastic properties -- a review, \href{https://doi.org/10.1111/j.1475-1305.2006.00258.x}{Strain 42, 69--80 (2006)}.
\bibitem{panreview} B. Pan, Digital image correlation for surface deformation measurement: historical developments, recent advances and future goals, \href{https://doi.org/10.1088/1361-6501/aac55b}{Measurement Science and Technology 29, 082001 (2018)}.
\bibitem{panwindow} B. Pan et al., Study on subset size selection in digital image correlation for speckle patterns, \href{https://doi.org/10.1364/OE.16.007037}{Optics Express 16, 7037 (2008)}.
\bibitem{schreier} H. W. Schreier and M. A. Sutton, Systematic errors in digital image correlation due to undermatched subset shape functions, \href{https://doi.org/10.1007/BF02410987}{Experimental Mechanics 42, 303--310 (2002)}.
\bibitem{lucary} H. Lu and P. D. Cary, Deformation measurements by digital image correlation: Implementation of a second-order displacement gradient, \href{https://doi.org/10.1007/BF02326485}{Experimental Mechanics 40, 393--400 (2000)}.
\bibitem{besnard} G. Besnard, F. Hild and S. Roux, Finite-element displacement fields analysis from digital images: application to Portevin--Le Ch\^atelier bands, \href{https://doi.org/10.1007/s11340-006-9824-8}{Experimental Mechanics 46, 789--803 (2006)}.
\bibitem{criteria} B. Pan, H. Xie and Z. Wang, Equivalence of digital image correlation criteria for pattern matching, Applied Optics 49, 5501 (2010).
\bibitem{path} B. Pan, Reliability-guided digital image correlation for image deformation measurement, Applied Optics 48, 1535 (2009).
\bibitem{smart} J. Zhao and B. Pan, Smart DIC: user-independent, accurate and precise DIC measurement with self-adaptively selected optimal calculation parameters, \href{https://doi.org/10.1016/j.ymssp.2024.111792}{Mechanical Systems and Signal Processing 222, 111792 (2025)}.
\bibitem{bouk} S. Boukhtache et al., When deep learning meets digital image correlation, \href{https://doi.org/10.1016/j.optlaseng.2020.106308}{Optics and Lasers in Engineering 136, 106308 (2021)}.
\bibitem{duan} X. Duan et al., Digital image correlation based on convolutional neural networks, \href{https://doi.org/10.1016/j.optlaseng.2022.107234}{Optics and Lasers in Engineering 160, 107234 (2023)}.
\bibitem{deepdic} R. Yang, Y. Li, D. Zeng and P. Guo, Deep DIC: Deep Learning-Based Digital Image Correlation for End-to-End Displacement and Strain Measurement, arXiv:2110.13720 (2021).
\bibitem{dicnet} Y. Wang and J. Zhao, DIC-Net: upgrade the performance of traditional DIC with Hermite dataset and convolution neural network, \href{https://doi.org/10.1016/j.optlaseng.2022.107278}{Optics and Lasers in Engineering 160, 107278 (2023)}.
\bibitem{dicno} Y. Zhou, X. Zhang and Z. Zhao, DICNO: a generalizable digital image correlation neural operator, \href{https://doi.org/10.1109/TIM.2025.3612640}{IEEE Transactions on Instrumentation and Measurement 74 (2025)}.
\bibitem{rthree} J. Yang, K. Qian and L. Wang, R$^3$-DICnet: an end-to-end recursive residual refinement DIC network for larger deformation measurement, \href{https://doi.org/10.1364/OE.505655}{Optics Express 32, 907--921 (2024)}.
\bibitem{raft} Z. Teed and J. Deng, RAFT: Recurrent All-Pairs Field Transforms for Optical Flow, ECCV (2020).
\bibitem{gma} S. Jiang et al., Learning to Estimate Hidden Motions with Global Motion Aggregation, ICCV (2021).
\bibitem{unsup} Y. Wang and C. Zhou, Unsupervised CNN-based DIC method for 2D displacement measurement, \href{https://doi.org/10.1016/j.optlaseng.2023.107981}{Optics and Lasers in Engineering 174, 107981 (2024)}.
\bibitem{task} B. Pan and Y. Liu, User-independent, accurate and pixel-wise DIC measurements with a task-optimized neural network, \href{https://doi.org/10.1007/s11340-024-01088-4}{Experimental Mechanics 64, 1199--1213 (2024)}.
\bibitem{cheng} X. Cheng et al., Solving digital image correlation with neural networks constrained by strain-displacement relations, \href{https://doi.org/10.1364/OE.475232}{Optics Express 31, 3865--3880 (2023)}.
\bibitem{mcnn} L. Wang et al., MCNN-DIC: a mechanical constraints-based digital image correlation by a neural network approach, \href{https://doi.org/10.1364/AO.498872}{Applied Optics 62, 9422--9429 (2023)}.
\bibitem{prior} X. Guo and J. Li, Robust Pixel-wise Digital Image Correlation under Large Motions and Illumination Variations via a Global-to-Local Hybrid Neural Field, \href{https://arxiv.org/abs/2611.01018}{arXiv:2611.01018} (2026).
\bibitem{kan} Z. Liu et al., KAN: Kolmogorov-Arnold Networks, arXiv:2404.19756 (2024).
\bibitem{scorr} M. Feng, X. Yuan, H. Xiao, N. Mou and S. Huang, A loosely coupled serial digital image correlation method based on deep learning, \href{https://doi.org/10.1016/j.measurement.2025.117783}{Measurement, 117783 (2025)}.
\bibitem{leumask} J. Leu et al., Machine learning-aided spatial adaptation for improved digital image correlation analysis of complex geometries, \href{https://doi.org/10.1111/str.70022}{Strain, e70022 (2026)}.
\bibitem{samone} A. Kirillov et al., Segment Anything, \href{https://doi.org/10.1109/ICCV51070.2023.00371}{ICCV (2023)}.
\bibitem{sam} N. Carion et al., SAM 3: Segment Anything with Concepts, \href{https://arxiv.org/abs/2511.16719}{arXiv:2511.16719} (2025).
\bibitem{suttonplane} M. A. Sutton et al., The effect of out-of-plane motion on 2D and 3D digital image correlation measurements, \href{https://doi.org/10.1016/j.optlaseng.2008.05.005}{Optics and Lasers in Engineering 46, 746--757 (2008)}.
\bibitem{luostereo} P. F. Luo, Y. J. Chao, M. A. Sutton and W. H. Peters, Accurate measurement of three-dimensional deformations in deformable and rigid bodies using computer vision, \href{https://doi.org/10.1007/BF02322488}{Experimental Mechanics 33, 123--132 (1993)}.
\bibitem{ncorr} J. Blaber, B. Adair and A. Antoniou, Ncorr: Open-Source 2D Digital Image Correlation Matlab Software, \href{https://doi.org/10.1007/s11340-015-0009-1}{Experimental Mechanics 55, 1105--1122 (2015)}.
\bibitem{duodic} D. Solav and A. Silverstein, DuoDIC: 3D Digital Image Correlation in MATLAB, \href{https://doi.org/10.21105/joss.04279}{Journal of Open Source Software 7, 4279 (2022)}.
\bibitem{multidic} D. Solav et al., MultiDIC: An Open-Source Toolbox for Multi-View 3D Digital Image Correlation, \href{https://doi.org/10.1109/ACCESS.2018.2843725}{IEEE Access 6 (2018)}.
\bibitem{icorr} J. Filho, L. Nunes and J. Xavier, iCorrVision-3D: An integrated python-based open-source Digital Image Correlation Software for in-plane and out-of-plane measurements (Part 2), \href{https://doi.org/10.1016/j.softx.2022.101132}{SoftwareX 19, 101132 (2022)}.
\bibitem{strainnet} G. Wang, L. Zhang and X. Yao, StrainNet-3D: real-time and robust 3-dimensional speckle image correlation using deep learning, \href{https://doi.org/10.1016/j.optlaseng.2022.107184}{Optics and Lasers in Engineering 158, 107184 (2022)}.
\bibitem{graft} Y. Liu, K. Qian and B. Pan, Deep 3D-DIC using a coarse-to-fine network for robust and accurate 3D shape and displacement measurements, \href{https://doi.org/10.1364/OE.549759}{Optics Express 33, 2031--2046 (2025)}.
\bibitem{zhongepi} F. Q. Zhong, P. P. Indurkar and C. G. Quan, Three-dimensional digital image correlation with improved efficiency and accuracy, \href{https://doi.org/10.1016/j.measurement.2018.06.022}{Measurement 128, 23--33 (2018)}.
\bibitem{qianepi} B. Qian, H. Pan, W. Shao, Y. Li and Y. Wang, An improved stereo matching algorithm based on digital image correlation in 3D shape measurement, \href{https://doi.org/10.1088/1361-6501/adbbc8}{Measurement Science and Technology 36, 045201 (2025)}.
\bibitem{reu} P. Reu, A study of the influence of calibration uncertainty on the global uncertainty for digital image correlation using a Monte Carlo approach, \href{https://doi.org/10.1007/s11340-013-9746-1}{Experimental Mechanics 53, 1661--1680 (2013)}.
\bibitem{geometry} L. Yu and B. Pan, Structure parameter analysis and uncertainty evaluation for single-camera stereo-digital image correlation with a four-mirror adapter, Applied Optics 55, 6936 (2016).
\bibitem{imaging} B. Pan, D. Wu and L. Yu, Optimization of a three-dimensional digital image correlation system for deformation measurements in extreme environments, Applied Optics 51, 4409 (2012).
\bibitem{balcaen} R. Balcaen et al., Stereo-DIC calibration and speckle image generator based on FE formulations, \href{https://doi.org/10.1007/s11340-017-0259-1}{Experimental Mechanics 57, 703 (2017)}.
\bibitem{zhang} Z. Zhang, A flexible new technique for camera calibration, \href{https://doi.org/10.1109/34.888718}{IEEE Transactions on Pattern Analysis and Machine Intelligence 22, 1330--1334 (2000)}.
\bibitem{hartley} R. I. Hartley and P. Sturm, Triangulation, \href{https://doi.org/10.1006/cviu.1997.0547}{Computer Vision and Image Understanding 68, 146--157 (1997)}.
\bibitem{lowe} D. G. Lowe, Distinctive image features from scale-invariant keypoints, \href{https://www.cs.ubc.ca/~lowe/papers/ijcv04.pdf}{International Journal of Computer Vision 60, 91--110 (2004)}.
\end{thebibliography}
\end{document}